\documentclass[aps,pre,10pt,twocolumn,nofootinbib,tightenlines,superscriptaddress,amsmath,amssymb,final,letterpaper,floatfix]{revtex4-1}

\usepackage[utf8]{inputenc}
\usepackage{graphicx}
\usepackage{amsmath,amssymb,amsthm}
\usepackage{bm}
\usepackage{color}
\usepackage[dvipsnames]{xcolor}
\usepackage{booktabs}
\usepackage{array}
\usepackage{multirow}
\usepackage{threeparttable}
\usepackage{rotating}
\usepackage[colorlinks=true,linkcolor=black,urlcolor=black,citecolor=black,anchorcolor=black,bookmarks=false]{hyperref}
\usepackage{xurl}
\DeclareMathOperator*{\median}{median}
\DeclareMathOperator{\logit}{logit}
\newcommand{\abs}[1]{\vert #1\vert}
\newcommand{\w}{\mathrm{w}}
\newcommand{\un}{\mathrm{u}}
\newcounter{suppsection}
\renewcommand{\thesuppsection}{S\arabic{suppsection}}
\newcommand{\suppsection}[2]{\refstepcounter{suppsection}\subsection{Appendix \thesuppsection. #1}\label{#2}}
\newcounter{suppsub}[suppsection]
\renewcommand{\thesuppsub}{\thesuppsection.\arabic{suppsub}}
\newcommand{\suppsub}[2]{\refstepcounter{suppsub}\subsubsection{\thesuppsub. #1}\label{#2}}
\newcounter{suppsubsub}[suppsub]
\renewcommand{\thesuppsubsub}{\thesuppsub.\arabic{suppsubsub}}
\newcommand{\suppsubsub}[2]{\refstepcounter{suppsubsub}\paragraph{\thesuppsubsub. #1}\label{#2}}
\newcommand{\CompactTableSetup}{%
\scriptsize
\setlength{\tabcolsep}{8pt}%
\renewcommand{\arraystretch}{1.24}%
\setlength{\heavyrulewidth}{0.10em}%
\setlength{\lightrulewidth}{0.06em}%
\setlength{\cmidrulewidth}{0.06em}%
}

\begin{document}

\title{Knowledge compression and reuse in AI and human contributions to mathematics}

\author{Yunkun He}
\thanks{Co-first author, see Author contributions.}
\affiliation{School of Governance and Policy Science, The Chinese University of Hong Kong, Hong Kong SAR, China}

\author{Hankun Jiang}
\thanks{Co-first author, see Author contributions.}
\affiliation{Department of Information Engineering, The Chinese University of Hong Kong, Hong Kong SAR, China}

\author{Junliu Jiang}
\affiliation{School of Governance and Policy Science, The Chinese University of Hong Kong, Hong Kong SAR, China}

\author{Xiaoyang Zhang}
\affiliation{Hong Kong Institute for Humanities and Social Sciences, The University of Hong Kong, Hong Kong SAR, China}

\author{Alec Kirkley}
\email{akirkley@hku.hk}
\affiliation{School of Computing and Data Science, The University of Hong Kong, Hong Kong SAR, China}

\begin{abstract}
Science is cumulative, with each new result building on earlier results. The abundant results now generated by AI agents are therefore useful for the advancement of science only if they compress knowledge effectively enough to be reused in later work. Shared libraries of formal mathematics now allow us to measure the compression and reuse of mathematical results, since every theorem is built from a common set of primitives through named definitions and lemmas, and dependency among the theorems is recorded precisely through their calls to one another. Here we define three dimensions of knowledge compression (conceptual, technical, and deductive) for the problem statements and proofs of Mathlib, the main library of the Lean proof assistant. From these dimensions we define a compression debt, which measures the extent to which a proof is written out in full instead of split into named lemmas that can be called in later work. Comparing 192 main theorems written by OpenAI's AI agents with the main theorems of 51 human-led projects and all 156,126 theorems in Mathlib, we find that all groups of authors are less likely to build on a theorem with higher compression debt, and that, conditioning on theorem length, AI agents build on theorems with the same compression debt as human authors. However, AI agents contribute theorems with a far higher compression debt, with written proofs that are roughly 20 times longer than the proofs of human authors for problem statements of similar length. We also find that future review and maintenance shorten the proofs of human authors, lowering their compression debt, but by only a few percent over several years, which is far less than what is required to close the gap in compression debt between AI and human authors. Our results reveal a gap between how AI uses and contributes to cumulative knowledge, and provide a quantitative framework for assessing how knowledge is organized for reuse across scientific fields.
\end{abstract}

\maketitle

\label{sec:intro}
Scientific knowledge accumulates because results are compressed into forms that later researchers can reuse. Laws compress complex natural phenomena into compact scientific truths~\cite{chaitin2006}, definitions compress recurring ideas into a single word, and lemmas allow later authors to reuse arguments without repeating them verbatim. Compression of this kind is what allows mathematics to be understood, and the advancement of human understanding, more than the production of new results, has been argued to be the aim of mathematical work~\cite{thurston1994}. This compression becomes more important as knowledge grows, because each new generation must absorb more existing knowledge before contributing new results~\cite{jones2009}.

AI now produces scientific results that pass the standard checks of many fields at a fraction of the former human time and effort~\cite{kusumegi2025,avigad2026age}. This change is most direct in mathematics, where a formal proof can be checked completely by machine~\cite{avigad2026age,avigad2026formalize}. Correct proofs are therefore abundant, but human judgment about which proofs deserve a place in the shared body of mathematics costs as much as before, a condition that has been called ``verification abundance, adjudication scarcity''~\cite{avigad2026age,kallel2026}. The resource that remains scarce is the organization of results for reuse, i.e., how well results are arranged so that other authors can understand the results and build on them. Here we ask whether this cumulative knowledge organization can be measured, and whether AI contributes to it in the same way that human authors do.

Formal mathematics allows both of these questions to be answered. In Mathlib, the main library of the Lean proof assistant~\cite{avigad2026formalize,li2026}, every \emph{declaration} (named definition, lemma, or theorem) records the definitions and lemmas it is built from, and any later declaration can \emph{call} an earlier declaration, i.e., refer to the earlier declaration by name in its statement or proof. The library therefore records exactly how knowledge accumulates by storing which earlier declarations each new declaration is built on, and which later declarations build on it. AI has now begun to contribute theorems built on this library, and may soon become a major contributor to the library itself. In October 2026, OpenAI published a collection of machine-verified mathematical results (which we call \emph{OpenAI's release} for brevity) written by AI agents (which we refer to as the \emph{AI authors}), including 192 main theorems that depend only on Mathlib~\cite{openai2026}. We define the \emph{main theorems} of OpenAI's release as the theorems listed in its catalogue, and the main theorems of a human project as the goals that the authors state explicitly in its documentation (Methods). We compare the main theorems of these AI authors with the main theorems of 51 human-led projects built on Mathlib (which we refer to as the \emph{human authors}), and also measure the calls made by the authors of Mathlib itself (which we refer to as the \emph{Mathlib contributors}). For each group of authors we measure the earlier theorems that the group builds on (i.e., the theorems that the group calls), and the new theorems that the group adds to the library (i.e., the theorems that the group writes).

AI is known to change how much people contribute to shared knowledge resources in other contexts. For example, questions posted on Stack Overflow fell after the release of ChatGPT~\cite{delrio2024}, and Wikipedia articles whose content overlaps with model output lost views~\cite{lyu2025}. AI has also been found to change what is contributed, as AI coding tools raise short term speed but also long term code complexity in open source projects~\cite{he2025}, and researchers who use AI publish more and are cited more, but the questions of their fields narrow~\cite{kusumegi2025,hao2026}. Meanwhile, studies of formal mathematics have measured the compression of individual proofs. Deductive compression, the ratio of written proof length to written statement length, has been defined for the theorems of Mathlib~\cite{aksenov2026}, and measures of this kind indicate that AI proofs are less compressed than human proofs. AI proofs have been found to realize less of the compression available in their proof terms~\cite{aryal2026} and to introduce more intermediate claims but reuse them less~\cite{dedeo2026proofs}, and in one AI release the proofs have been identified as being hundreds of times longer than their statements~\cite{kallel2026}. However, these studies measure each proof in isolation, and do not show whether or not a less compressed proof is built on less often by later work. A poorly compressed proof is a cost to later work (and, ultimately, to the sustainable accumulation of verifiable scientific knowledge) only if other authors are less willing to build on such a proof, and no existing study has addressed this question of how the reuse of results is associated with compression. In addition, no existing study compares the results that one contributor builds on with the results that the same contributor adds.

The organization of a result for reuse concerns \emph{depth}, or how well the result is arranged so that other authors can build on it. Meanwhile, existing science of science research primarily measures \emph{breadth}, or how widely work ranges across questions and topics~\cite{uzzi2013,hao2026}. Citations do not indicate depth, because a paper can cite another paper without depending on the cited work, and citations miss much of the work that a paper builds on~\cite{meng2024}. On the other hand, in formal mathematics a call from one declaration to another is a dependency enforced by the compiler. In this context, every declaration can therefore be traced through its dependencies down to the primitives of the language, so depth becomes directly measurable.

Here we measure the organization of theorems in Mathlib from two kinds of data. The first is the \emph{compression} of a theorem, which we compute from the lengths of its statement and its proof, and since the statement and the proof call earlier definitions and lemmas, we can measure the lengths of each in two different ways. The \emph{written length} counts the tokens (symbols such as operations, quantifiers, and calls) as the author wrote them, with each call to an earlier definition or lemma counted as 1 token. Meanwhile, the \emph{unfolded length} counts the tokens after every call is replaced by the content of the definition or lemma that is called, down to the \emph{primitives} of Lean's core library (the symbols built into the language itself), so that only primitives remain~\cite{aksenov2026}. For example, a call to ``Continuous'' is 1 token in the written length, but in the unfolded length the call is replaced by the definition of continuity, whose own calls are replaced in turn. The statement of the mean value theorem is consequently 24 tokens long as written and 63,123 tokens long when unfolded. The two lengths (written and unfolded) of the statement and of the proof then give three independent coordinates of compression and a \emph{compression debt} (see Results), which is high when a theorem is poorly organized for reuse. The second kind of data we use to measure the organization of Mathlib theorems is the \emph{reuse} of a theorem, i.e., which authors call the theorem in later proofs. Because the theorems in OpenAI's recent release are too new to have been called, we first determine which theorems in the existing library are called more often, and then place the main theorems of AI authors on the same scale of compression debt as the human authors' main theorems.

We measure all 156,126 theorems in Mathlib, together with the 192 main theorems of OpenAI's release and the 110 main theorems of human authors (the latter two are built on Mathlib but are not part of it), and report four findings. First, every group of authors is less likely to call a theorem the higher the compression debt of the theorem, and both AI and human authors avoid calling theorems with high compression debt. Second, AI authors call Mathlib theorems with a slightly lower compression debt than human authors do, and this difference disappears when the lengths of the theorems are held fixed. Third, the main theorems of AI authors have a far higher compression debt than the main theorems of human authors, with written proofs that are roughly 20 times longer for statements of similar length in the same field. The written proofs of AI authors are also roughly 7 times longer when the statements and proofs have the same unfolded length (i.e., the same length once every call is unfolded down to Lean's core primitives). Almost all of this difference between AI and human proof length lies in the supporting lemmas, as most AI main theorems rely on lemmas written specifically for the individual main theorem, and in many cases these lemmas together are longer than an entire human project. Fourth, review and maintenance lower the compression debt of the theorems of human authors, but by less than 20\% of the gap between AI and human main theorems, even over several years. Because compression is associated with reuse for both human and AI authors, compression can be used to evaluate how AI systems can more effectively contribute to knowledge across scientific fields.

\section{Results}
\label{sec:results}

\begin{figure*}[tbp]
\centering
\includegraphics[width=\textwidth]{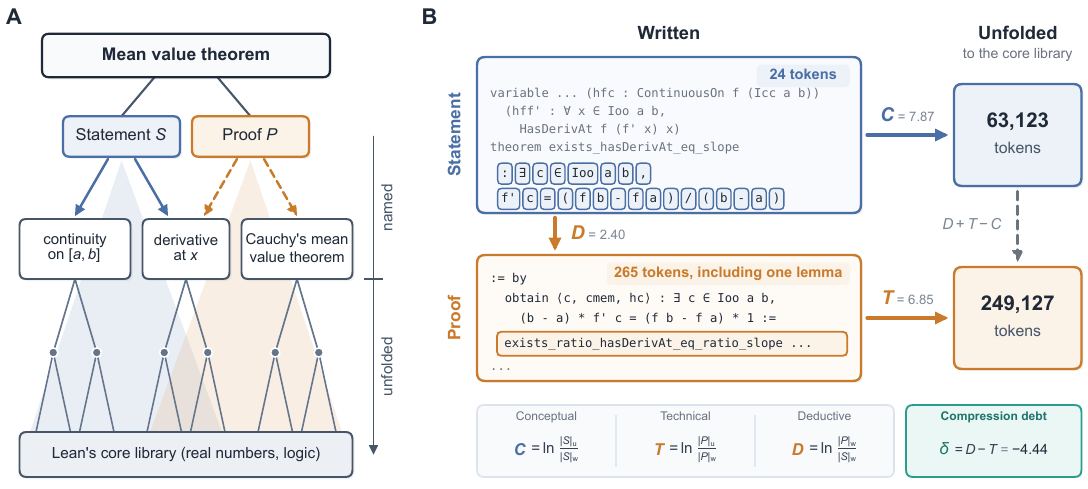}
\caption{\textbf{Written and unfolded lengths of a theorem in the Mathlib library.} (A) Statement and proof of the mean value theorem, which assumes continuity on $[a,b]$ and a derivative at each interior point. The proof calls Cauchy's mean value theorem, which itself calls Rolle's theorem. Unfolding replaces each call by the content that is being called, recursively down to the primitives of Lean's core library. Thus, the earlier declarations that the statement depends on (blue) and that the proof depends on (orange) grow in number at each level of unfolding. (B) The same theorem as written in Mathlib, in which each boxed piece of the statement is 1 token and a call to an earlier definition or lemma counts as 1 token. The gray lines give the name of the theorem and the hypotheses that are declared once and shared by several theorems in the same Lean file (these lines are not counted, because they are written only once and shared). The written proof has 265 tokens, counting its own tokens and the tokens of the one lemma that was written for the theorem, and unfolding every call down to the primitives of Lean's core library gives 63,123 tokens for the statement and 249,127 tokens for the proof. The log ratios $C$, $T$, and $D$ follow three edges of the square, with diagonal $D+T-C$.}
\label{fig:overview}
\end{figure*}

We measure the statement $S$ and the proof $P$ of every declaration in Lean (a definition, lemma, or theorem) in two ways (Fig.~\ref{fig:overview}(A) and (B)). We define the written length as the number of tokens that the author wrote, with each call to an earlier definition or lemma counted as 1 token. We define the unfolded length as the number of tokens after every call is replaced with the content that is called, recursively down to the primitives of Lean's core library~\cite{aksenov2026}, such that a statement or proof that relies on many earlier declarations is short as written and long when unfolded. (These two lengths have been introduced as the ``wrapped length'' and the ``unwrapped length'' in previous work~\cite{aksenov2026}. We use different names here because we also count the lemmas written for the proof (Eq.~\ref{eq:written}), so that the written length of a proof measures everything the author writes for a theorem rather than a single declaration.)

\begin{table*}[tbp]
\centering
\caption{Terminology for measuring the compression of mathematical theorems, with the mean value theorem as a worked example.}
\label{tab:terms}
\begin{threeparttable}
\CompactTableSetup
\begin{tabular}{@{}l c p{0.43\textwidth} >{\raggedright\arraybackslash}p{0.19\textwidth}@{}}
\toprule
\textbf{Term} & \textbf{Symbol} & \textbf{Definition} & \textbf{Mean value theorem} \\
\midrule
Declaration & --- & Named definition, lemma, or theorem in Lean, with a statement and a proof (for a definition, its type and its body) & The mean value theorem, and Cauchy's mean value theorem that it calls\\
Call & --- & Reference to an earlier definition, lemma, or theorem by name in a statement or a proof, counted as 1 token in the written length & The proof calls Cauchy's mean value theorem \\
Primitive & --- & Symbol built into the language itself, at which the unfolding process stops& $\forall$, $\to$, $=$, and $\exists$ \\
Written length of the statement & $\abs{S}_\w$ & Tokens of the statement as the author wrote them, with each call to an earlier definition or lemma counted as 1 token & 24 tokens \\
Unfolded length of the statement & $\abs{S}_\un$ & Number of primitives in the statement after every call is replaced by the content that is called & 63,123 tokens \\
Written length of the proof & $\abs{P}_\w$ & Tokens of the proof and its lemmas, as the author wrote them& 265 tokens \\
Bare proof length & $\abs{P}_\mathrm{b}$ & Tokens of the proof of the theorem itself, without the lemmas written for it & 71 tokens (with 194 tokens in the single lemma written for it)\\
Unfolded length of the proof & $\abs{P}_\un$ & Number of primitives in the proof after every call is replaced by the content that is being called (already includes the lemmas written for the proof)& 249,127 tokens \\
\midrule
Conceptual compression & $C$ & Growth of the problem statement when the definitions named in the statement are unfolded, $\ln(\abs{S}_\un/\abs{S}_\w)$& $\ln(63{,}123/24)=7.87$ \\
Technical compression & $T$ & Growth of the proof when the lemmas called in the proof are unfolded, $\ln(\abs{P}_\un/\abs{P}_\w)$ & $\ln(249{,}127/265)=6.85$ \\
Deductive compression & $D$ & Length of the written proof relative to the written statement, $\ln(\abs{P}_\w/\abs{S}_\w)$ & $\ln(265/24)=2.40$ \\
Compression debt & $\delta$ & Deductive compression minus technical compression, $D-T$ & $-4.44$ \\
\bottomrule
\end{tabular}
\begin{tablenotes}[flushleft]
\footnotesize
\item The lengths associated with the mean value theorem are shown in Fig.~\ref{fig:overview}(B). 
\end{tablenotes}
\end{threeparttable}
\end{table*}

To compare the different lengths associated with a theorem, we follow the minimum description length principle~\cite{rissanen1978}. Supposing that a total of $V$ symbols (e.g. primitives, named lemmas) are available for use, a fixed-length code can be used to specify a statement or a proof of $n$ tokens with $n\log V$ bits. Thus, under such an encoding the compression achieved by replacing a text of $n_1$ tokens with an equivalent text of $n_2$ tokens is the ratio of the two description lengths, $n_1\log V/(n_2\log V)=n_1/n_2$. (A complete code would also require specifying the dictionary of names, which adds the same constant to every theorem and therefore does not change any comparison.) We take the logarithm of each such ratio, $\ln(n_1/n_2)=\ln n_1-\ln n_2$, which turns ratios into differences that add and allows the coordinates below to form a linear basis. We therefore define three coordinates of compression as
\begin{equation}
\begin{aligned}
C &= \ln\frac{\abs{S}_\un}{\abs{S}_\w},\\
T &= \ln\frac{\abs{P}_\un}{\abs{P}_\w},\\
D &= \ln\frac{\abs{P}_\w}{\abs{S}_\w},
\end{aligned}
\label{eq:coordinates}
\end{equation}
where $\abs{S}_\w$ and $\abs{S}_\un$ are the written and unfolded lengths of the statement, and $\abs{P}_\w$ and $\abs{P}_\un$ are the written and unfolded lengths of the proof (Table~\ref{tab:terms}).

\emph{Conceptual compression} $C$ is the compression achieved by naming definitions in the problem statement, and is high when a short statement names definitions with long content. \emph{Technical compression} $T$ is the compression achieved by naming lemmas in the proof, and is high when a short proof calls lemmas with long proofs. \emph{Deductive compression} $D$ compares the written proof with the written statement, and is high when the written proof is long relative to the written statement~\cite{aksenov2026}. Because every coordinate is a difference of logarithms, a change in the unit of length cancels, so the four lengths have three degrees of freedom and the coordinates $C$, $T$, and $D$ form a linear basis (Appendix~\ref{supp:basis}). The logarithmic transformation also naturally suits the observed lengths in practice, which span several orders of magnitude. Table~\ref{tab:terms} lists these quantities with their values for the mean value theorem.

Each theorem is therefore a point $(C,T,D)$ in a cube whose corners correspond to different kinds of theorems (Supplementary Fig.~\ref{fig:axes}(A)). A \emph{routine fact}, such as a one-line simplification lemma, has low values on all three axes, while a \emph{major theorem} of a developed theory has high values on all three axes. Meanwhile, a \emph{monolithic answer}, which builds on few earlier declarations, has a plain statement and a long proof that calls few lemmas, so $D$ is high and both $C$ and $T$ are low. We can use these axes to define the compression debt as
\begin{equation}
\delta = D - T,
\label{eq:debt}
\end{equation}
which is high when an author writes a long proof and delegates little of the argument to existing named theorems, and low when a short proof calls lemmas that already contain most of the argument. Since a theorem with a high compression debt leaves most of its argument outside named lemmas that can be called by other authors, we use the compression debt to measure how well a theorem is organized for reuse, with a lower compression debt indicating a better-organized theorem. Removing the average $L=(C+T+D)/3$ leaves a plane that shows the balance among the three coordinates independently of the size of a theorem, and in which $\delta$ is one of three directions (Supplementary Fig.~\ref{fig:axes}(B) and (C)). Importantly, the compression debt is a continuous measure, so we do not need to define different classes of theorems separated by any pre-specified threshold.

We measure the compression debt over everything that an author writes for a theorem, i.e., the proof of the theorem together with every lemma and definition written for the theorem, with the written proof length $\abs{P}_\w$ of a main theorem the total written length of these declarations (Eq.~\ref{eq:written}). For example, the mean value theorem in Mathlib has a statement of 24 tokens and a written proof length of 265 tokens, which includes one lemma written for the proof (Fig.~\ref{fig:overview}(B)), and a compression debt of $\delta=-4.44$. The compression debt is low because the short written proof delegates most of the argument to named lemmas. Meanwhile, the proof of the circulant Hadamard conjecture by AI authors has a statement of nearly the same length (23 tokens), but a written proof of 61,087 tokens, roughly 230 times the written proof length of the mean value theorem, and a compression debt of $\delta=+5.28$. Two theorems with statements of nearly the same length can therefore differ substantially in compression debt (Appendix~\ref{supp:short}).

To relate the compression of theorems to their future reuse, we measure the calls to each Mathlib theorem. A call to a theorem is counted when the call is made in a later declaration by someone other than the authors of the theorem, and we record calls from the three groups of authors (Mathlib contributors, AI authors, and human authors). For each AI main theorem or human project, we then compare the compression debt of the called Mathlib theorems (Fig.~\ref{fig:take}) with the compression debt of the written main theorems (Fig.~\ref{fig:write}).

\subsection{Fewer calls to theorems with high compression debt}
\label{sec:results-callers}
A high compression debt is a cost to a shared library of knowledge only if authors avoid building on theorems with a high compression debt, so we first test whether authors avoid such theorems. Because the theorems of AI authors are too new to have been called by later work, we use 23,020 theorems that are already in Mathlib, and for each group of authors, we fit a logistic regression of whether each theorem is called on the compression debt of the theorem, comparing theorems within the same field and entry period (Methods). We hold the unfolded proof length and statement length fixed, so that the compression debt varies only through the written proof length (Eq.~\ref{eq:coordinates-i}), and report the association as an odds ratio per doubling of written proof length.

\begin{figure*}[tbp]
\centering
\includegraphics[width=\textwidth]{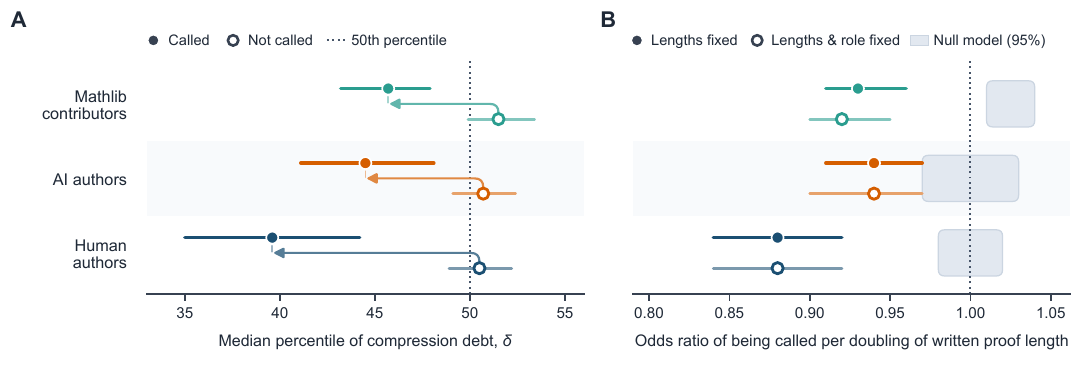}
\caption{\textbf{Compression debt and odds of being called in later work.} (A) Median percentile of the compression debt $\delta$ (ranked within each bin of field and entry period) of the Mathlib theorems that a group of authors calls (filled circles) and does not call (open circles). Arrows point from the theorems not called to the theorems called. Bars give 95\% confidence intervals, and the dotted line marks the 50th percentile. (B) Odds ratio of being called per doubling of written proof length, with statement length and unfolded proof length held fixed (filled circles), and with the role of the theorem also held fixed (open circles). Bars give 95\% confidence intervals, and gray rectangles give the 95\% range of the same odds ratio in 1,000 random acyclic graphs of the null model (Appendix~\ref{supp:nulluse}). The dotted line marks the line of no association.}
\label{fig:callers}
\end{figure*}

Figure~\ref{fig:callers}(A) and (B) provide the results of this test, showing that every group of authors is less likely to call a theorem when the theorem has higher compression debt. For every group of authors, the theorems that were called have a lower median compression debt than the theorems that were not called, falling at the 40th to 46th percentile compared with the 51st to 52nd percentile of compression debt (Fig.~\ref{fig:callers}(A)). The share of theorems called also falls across the bins of 20 percentiles of compression debt for every group (Supplementary Fig.~\ref{fig:quint}(A)). With statement length and unfolded proof length held fixed, each doubling of written proof length lowers the odds of being called by 7\% for Mathlib contributors, by 6\% for AI authors, and by 12\% for human authors (Fig.~\ref{fig:callers}(B)). AI authors and Mathlib contributors are therefore equally sensitive to written proof length (the ratio of their odds ratios is 1.00 $[0.97, 1.04]$, where numbers in brackets give 95\% confidence intervals throughout), while the human authors of the projects studied are more sensitive than both groups (ratios of 0.94 $[0.90, 0.98]$ against Mathlib contributors and 0.93 $[0.89, 0.98]$ against AI authors). The association is not explained by the length of proofs, since within every bin of 20 percentiles of unfolded proof length (above the shortest 20\%), all slopes are negative, with 11 of them having a confidence interval that falls below zero (Supplementary Fig.~\ref{fig:quint}(B)).

The association also holds when we additionally hold fixed the role of a theorem, such as whether the theorem is a simplification lemma marked for use by Lean's \texttt{simp} tactic (Fig.~\ref{fig:callers}(B) and Supplementary Table~\ref{tab:assoc}). Additionally, to test whether the association arises in reverse, because theorems are shortened after they are called, we repeat the analysis among the 8,008 theorems whose lines have not changed since they entered Mathlib, finding that the association still holds.

The written proof length of a theorem consists of the bare proof of the theorem and the supporting lemmas that enter Mathlib together with the theorem. We find that the bare proof by itself is not associated with fewer calls for any group of authors (Supplementary Table~\ref{tab:assoc}). AI and human authors both call theorems with long bare proofs as often as theorems with short bare proofs, while Mathlib contributors call theorems with long bare proofs slightly more often. This implies that the association between written proof length and being called comes from the supporting lemmas, suggesting that all three groups of authors may tend to avoid theorems that arrive with many new supporting lemmas, rather than theorems whose bare proofs themselves are long.

To test whether the structure of the library alone produces the association, we use a null model that redraws at random which theorem each call points to, from the same field group and among the theorems that were available to the author at the time, while fixing the number of calls made by each declaration. We find that none of 1,000 random acyclic graphs reproduces the observed association for any group (gray rectangles in Fig.~\ref{fig:callers}(B) and Appendix~\ref{supp:nulluse}), so the structure of the library alone does not produce the association.

\subsection{Compression debt of the theorems called by AI authors}
\label{sec:results-take}
We next compare the compression debt of the theorems called by AI authors with the compression debt of the theorems called by human authors. For each AI main theorem and each human project, we take the median compression debt of the Mathlib theorems called, giving group medians of $-4.55$ for AI authors and $-4.09$ for human authors, which are both close to the median of $-4.74$ for all Mathlib theorems (Fig.~\ref{fig:take}(A)). The theorems called by AI authors therefore have a slightly lower compression debt (a difference of $-0.46$ $[-0.61, -0.09]$), and this difference is not explained by the larger size of the release (a subsample of OpenAI's release that calls as many distinct theorems as human authors gives a median of $-4.58$).

Since the compression debt grows with the length of a proof and its statement, we also compare the residual of $\delta$ after regressing $\delta$ on unfolded proof length and statement length over all Mathlib theorems (Eq.~\ref{eq:residual}). On this residual scale, the difference between AI authors and human authors becomes $+0.14$ $[-0.10, 0.51]$, with a confidence interval that includes zero (Fig.~\ref{fig:take}(B)), so the lower compression debt of the theorems called by AI authors is explained by the lengths of these theorems. The difference in the theorems called by the two groups of authors is also small compared with the difference in the main theorems written (next section), as the upper end of its confidence interval, 0.51, is less than 1/8 of the difference of 4.15 in the compression debt of the main theorems. However, a similar compression debt after length adjustment does not imply that the two groups call the same theorems, as while AI authors and human authors share a core of the Mathlib library, the calls of AI authors are more concentrated on the most popular theorems (Appendices~\ref{supp:overlap} and~\ref{supp:concentration}).

\subsection{Compression debt of the main theorems written by AI authors}
\label{sec:results-give}
\begin{figure*}[tbp]
\centering
\includegraphics[width=\textwidth]{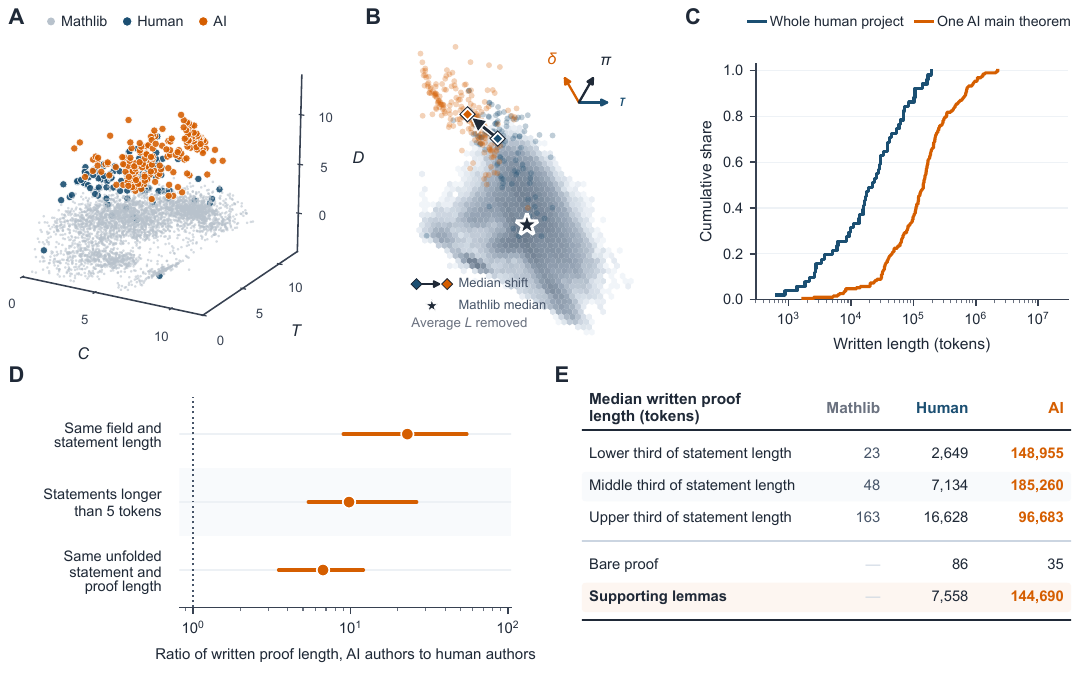}
\caption{\textbf{Compression debt of main theorems written by AI and human authors.} (A) Main theorems of AI authors (orange), human authors (blue), and a random sample of 4,000 Mathlib theorems (gray) in the space of the compression coordinates $C$, $T$, and $D$. (B) Projection of (A) onto the plane orthogonal to $(1,1,1)$, which removes the average $L=(C+T+D)/3$ and keeps the directions $\tau$, $\delta$, and $\pi$ (Supplementary Fig.~\ref{fig:axes}(C)). The shade gives the number of Mathlib theorems on a log scale and the star marks the Mathlib median. The arrow joins the median human main theorem to the median AI main theorem. (C) Cumulative distributions of the written proof length of single AI main theorems and of the written length of entire human projects. (D) Ratio of the written proof length of AI authors to that of human authors for main theorems within the same field and within the same third of written statement length (top), for the same comparison without the main theorems whose statements have five tokens or fewer (middle), and for main theorems with the same unfolded statement length and unfolded proof length (bottom). Bars give 95\% confidence intervals, and the dotted line marks a ratio of 1. (E) Median written proof length of Mathlib theorems and main theorems of human and AI authors for the lower, middle, and upper thirds of written statement length, together with the median written length of bare proofs and the supporting lemmas written for these proofs.}
\label{fig:write}
\end{figure*}

We next test whether the main theorems that AI authors write differ from the main theorems of human authors. We compare the main theorems of the two groups within the same field and for the same statement length (top, middle, and bottom thirds), and define the \emph{displacement} of a coordinate as the difference between AI authors and human authors averaged over these combinations of field and statement length (Eq.~\ref{eq:displacement}). We find that the main theorems of AI authors have a much higher compression debt than the main theorems of human authors, with a displacement in compression debt of $\Delta\delta=+4.15$ $[2.75, 5.83]$. The difference comes mainly from deductive compression, which is higher for AI authors by $\Delta D=+3.13$ $[2.19, 4.01]$ and indicates that AI authors write far longer proofs than human authors for statements of the same length. Meanwhile, technical compression is lower for AI authors by $\Delta T=-1.13$ $[-1.79, -0.56]$. A displacement of $+3.13$ in $D$ on the log scale corresponds to a factor of $e^{3.13}$, such that the written proofs of AI authors are roughly 20 times longer than the proofs of human authors for statements of similar length in the same field (Fig.~\ref{fig:write}(D) and (E)), with a median of 144,708 tokens against 8,748 tokens (Supplementary Table~\ref{tab:samples}). In the space of the compression coordinates $(C,T,D)$, the main theorems of AI authors therefore lie farther along the direction of $\delta$ (toward higher $D$ and lower $T$) than the main theorems of human authors, which in turn lie beyond the bulk of the Mathlib library (Fig.~\ref{fig:write}(A) and (B)).

\begin{figure*}[tbp]
\centering
\includegraphics[width=\textwidth]{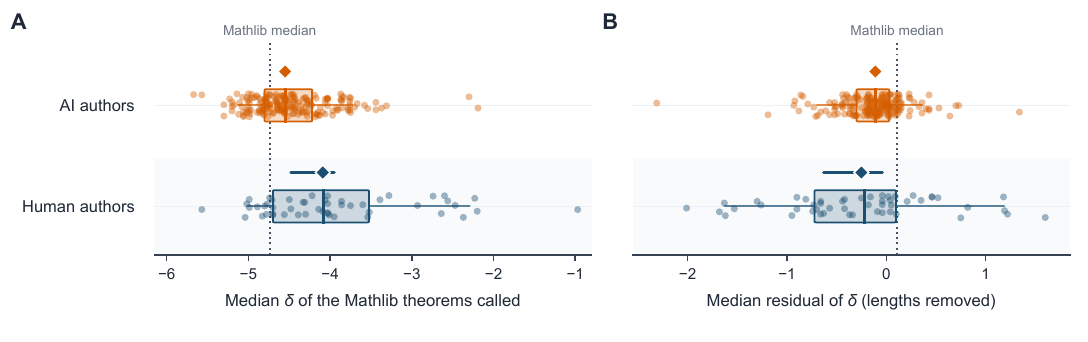}
\caption{\textbf{Compression debt of the Mathlib theorems called by AI and human authors.} (A) Median compression debt $\delta$ of the Mathlib theorems called by each AI main theorem or human project (points). Boxes give the 25th and 75th percentiles and whiskers give the 5th and 95th percentiles. Diamonds give the group medians with their 95\% confidence intervals, and the dotted line gives the median over all of Mathlib. (B) The same comparison for the residual of $\delta$ after regression on unfolded proof length and statement length over all Mathlib theorems.}
\label{fig:take}
\end{figure*}

The factor of 20 above that differentiates the compression debt of AI and human theorems depends on how statement length is measured, because the written statement length does not include the definitions written for a statement (while the written proof length includes the lemmas written for the proof), and OpenAI's release often states a main theorem through its own definitions (e.g., \texttt{theorem main : Statement}). A third of the AI main theorems therefore have a statement of five tokens or fewer, compared with 11\% of the human main theorems. However, without these main theorems the written proofs of AI authors are still roughly 10 times longer $[5.4, 26]$ than the proofs of human authors. Additionally, one could imagine that AI main theorems may be more challenging than human main theorems, as their unfolded statements and proofs are longer. Thus, to compare main theorems that rest on the same amount of mathematical content, we fit a regression that holds the unfolded statement length and the unfolded proof length fixed (Methods), finding that the written proofs of AI authors are still roughly 7 times longer $[3.5, 12.1]$ than those of human authors (Fig.~\ref{fig:write}(D)). Neither comparison depends on how definitions in statements are counted (Appendix~\ref{supp:support}).

The difference in compression debt between human and AI theorems thus lies in the supporting lemmas and not in the proofs of the main theorems themselves (Fig.~\ref{fig:write}(E)). The bare proof of an AI main theorem is in fact shorter than that of a human main theorem (a median of 35 tokens, compared with 86), while the supporting lemmas written for an AI main theorem are roughly 19 times longer (a median of 144,690 tokens, compared with 7,558). AI main theorems rely on a median of 965 supporting declarations (lemmas and definitions), and 93\% of the declarations that support the AI main theorems support only one of the main theorems. Additionally, for 93\% of the AI main theorems, the proof and supporting lemmas written for a single main theorem are longer than the median human project (Fig.~\ref{fig:write}(C)). Meanwhile, the individual lemmas of the human and AI author groups are of similar size, with a median proof of 33 tokens in the release and 25 tokens in the human projects (and 9 tokens for Mathlib contributors). A similar share of the theorems are also helpers that only one other declaration in the same file calls (42\% in the release and 36\% in the human projects). AI authors and human authors therefore differ less in how they write each lemma than in how much they write for each main theorem.

To test whether the difference of 4.15 in compression debt depends on our choices of sample and definition, we first repeat the comparison with (1) the full human sample, (2) an alternative method of unfolding, (3) only the human projects built on recent versions of Lean, and (4) the written length taken over the whole project. In every case the confidence interval for the difference lies above zero (Supplementary Table~\ref{tab:robust}), so the difference does not depend on these choices. Second, since main theorems from the same paper in OpenAI's release may share many supporting lemmas, these main theorems are not independent observations. To test whether this dependence makes our confidence interval too narrow, we resample entire papers in place of single main theorems, which gives nearly the same interval for $\Delta\delta$ ($[2.60, 5.71]$, compared with $[2.75, 5.83]$).

Finally, the compression debts of the theorems that AI authors call and of the main theorems that AI authors write lie far apart. The theorems called by both groups have compression debts close to the Mathlib median of $-4.74$ (Fig.~\ref{fig:take}(A)), while no Mathlib theorem has a compression debt as high as the median AI main theorem (6.59), and only 166 Mathlib theorems reach the median human main theorem (2.95). AI authors therefore call theorems with a low compression debt but write main theorems whose compression debt lies beyond that of every theorem in the library.

\subsection{Shortening of proofs by revision}
\label{sec:results-revise}
\begin{figure*}[tbp]
\centering
\includegraphics[width=\textwidth]{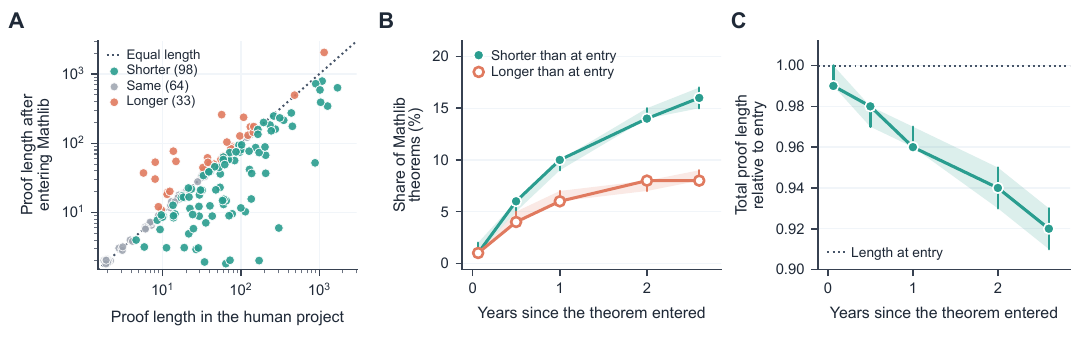}
\caption{\textbf{Shortening of human authors' proofs by revision.} (A) Proof length (the bare proof together with the helper lemmas in the same file) of 195 theorems of human projects in the project (horizontal axis) and after the theorems enter Mathlib (vertical axis). Gray, teal, and coral circles give proofs whose length in Mathlib is the same, shorter, or longer respectively, and points are jittered by up to 8\% so that proofs of equal length remain visible. (B) Share of 21,009 Mathlib theorems whose bare proof is shorter (filled circles) or longer (open circles) than at entry, at times after entry. (C) Total bare proof length of the same Mathlib theorems relative to the total at entry. Bars give 95\% confidence intervals from resampling the commits introducing the theorems, with dotted lines marking equal lengths in (A) and a ratio of 1 in (C).}
\label{fig:revise}
\end{figure*}

To test whether revision could close the gap between the compression debts of AI and human theorems, we measure how much later revisions shorten the proofs of human authors, as a shorter proof of the same statement has a lower compression debt. We first follow the theorems of human projects that later enter Mathlib, identifying 195 theorems whose written statement length changes by less than a factor of 2 and appear in Mathlib under the same name after their initial project version (Methods). We find that the proofs in Mathlib have the same length as in the project for 64 of these theorems, are shorter for 98 theorems, and are longer for 33 theorems, such that 75\% $[64, 82]$ of the proofs that change become shorter when they enter Mathlib (Fig.~\ref{fig:revise}(A)). Among the proofs that change, the median ratio of the length in Mathlib to the length in the project is 0.80 $[0.67, 0.89]$.

We next follow 21,009 Mathlib theorems from the commit where they are first introduced. We measure the bare proof of each theorem 23 days, 6 months, 1 year, and 2 years after entry, as well as at the Mathlib version that we measure (a median of 2.6 years after entry). The share of theorems with a shorter proof than at entry grows to 16\% $[15, 17]$, while the share with a longer proof than at entry levels off at 8\% $[8, 9]$ (Fig.~\ref{fig:revise}(B)). Consequently, the total length of these proofs falls to 0.92 $[0.91, 0.93]$ of its length at entry (Fig.~\ref{fig:revise}(C)).

Revision therefore shortens the proofs of human authors, but by far less than is required to close the compression debt gap between AI and human theorems. In terms of compression debt directly, maintenance lowers the compression debt of the Mathlib theorems by 0.13 $[0.11, 0.14]$ on average over a median of 2.6 years, and review lowers the compression debt of the theorems that enter Mathlib by 0.68 $[0.54, 1.02]$ on average, compared with the compression debt gap of 4.15 between AI and human theorems (Methods). (Meanwhile, the total length of these Mathlib proofs falls by roughly 3\% per year.) If the proofs of AI authors became shorter at this rate, closing the factor of 20 between the written proofs of AI and human authors would take roughly 100 years, and even closing the factor of 7 for main theorems that rest on the same amount of mathematics would take at least 55 years at the fastest rate within the associated confidence interval. Meanwhile, review when a theorem enters Mathlib shortens the median length of changed proofs by a factor of roughly 1.25, far less than the factors of 7 to 20 between AI and human main theorems. The gap we observe in compression debt would therefore remain large if the AI main theorems were revised at the same pace as the rest of Mathlib.

Meanwhile, AI authors can also write a much shorter proof of the same theorem. For example, OpenAI's release proves the complete Crouzeix inequality twice, in two papers dated three days apart, with written proofs of 134,940 and 66,716 tokens. The release itself has not been revised so far, as none of its 305,755 theorems changed length in the 23 days of its public history.

\section{Discussion}
\label{sec:discussion}
From the lengths of statements and proofs alone, three coordinates of compression can be used to measure how well a theorem in a shared library is organized for reuse. Here we separate the three axes of compression that form a basis, defining the compression debt over a theorem together with the lemmas written for the theorem. We find that AI and human authors are both less likely to call a theorem the higher the compression debt of the theorem, with both AI and human authors avoiding theorems with a high compression debt. However, AI authors produce new theorems with a far higher compression debt, with written proofs that are roughly 20 times longer than the proofs of human authors for statements of similar length within the same field, and roughly 7 times longer for main theorems that rely on the same amount of mathematical content. Finally, we have shown that the proofs of human authors become shorter when they enter Mathlib and over years of maintenance, but by far less than the amount required to close this compression debt gap between AI and human contributions. These results highlight a gap between how AI uses and contributes to cumulative knowledge by separating the production of correct work from the production of work that other authors can build on. In existing work, OpenAI's release has been measured by proof-term compression~\cite{aryal2026}, and paired human and AI proofs of competition problems have also been compared~\cite{dedeo2026proofs}. Differences in the same direction as our result on compression have been found in both studies, but neither study follows theorems to the library level or to the authors who call these theorems, which is needed to show whether a less compressed proof is built on less often by later work.

Additionally, an AI release has been described that does not use the definitions of the shared library and introduces its own~\cite{kallel2026}. Here we measure a different object, the calls made inside proofs, and find that AI authors call theorems of the library with a compression debt slightly lower than the compression debt of the theorems called by human authors, with a difference that disappears when the lengths of the theorems are held fixed. AI has also been predicted to produce incompressible ``alien lemmas''~\cite{dedeo2024hard}, and our result on compression debt tests this prediction across a whole release of AI-generated proofs, finding that the lemmas written by AI authors are compressed internally but are written largely for a single main theorem with little potential for reuse. Meanwhile, centrality in Mathlib has been used as a proxy for mathematical value, but it is found to reflect the infrastructure of the language more than mathematical relevance~\cite{li2026,dedeo2024aleph}. We therefore validate compression with the behavior of real authors and not with centrality in this study.

The high compression debt we find in the main theorems of AI authors may reflect the cost of building on existing theorems. While a person has to find and understand a lemma before calling it, this cost is repaid when the person writes general lemmas that later authors can then call in turn. On the other hand, an AI agent can write a new lemma for each step at a far lower cost, so the agent gains less from organizing an argument into general lemmas that can be called by others. Consistent with this explanation, AI authors do split their arguments into named lemmas, but into lemmas written specifically for a single main theorem. The same cost may explain why human authors, who build projects on the library from outside, are more sensitive to written proof length than Mathlib contributors (Fig.~\ref{fig:callers}(B)).

Our results also have implications for the review capacity of shared libraries. The part of OpenAI's release that is built on by its main theorems (i.e., the files of the main theorems and every file of the release that they import, either directly or indirectly) contains 448,841 declarations. At a mean of 8.6 declarations per human pull request in existing Mathlib contributions (Appendix~\ref{supp:review}), human verification of this release would require roughly 52,000 pull requests, which is around 19 times the current backlog of 2,703 pull requests awaiting human review. Moreover, review and maintenance shorten the proofs of human authors by only a few percent over several years (Fig.~\ref{fig:revise}). Thus, review at the current pace of Mathlib would not by itself remove the compression debt of OpenAI's release.

The compression debt of a theorem can be computed once the theorem enters a shared library, but calls to the theorem accumulate over years. Since each doubling of written proof length is associated with odds of being called that are 6\% to 12\% lower (depending on the group of authors), the compression debt can serve as an early indicator of whether a contribution will be built on in future work. The compression debt also gives a target for training that does not require waiting for later calls, as an agent can be rewarded for writing theorems with the same compression as the theorems it calls. Future work could test whether training agents toward this target lowers their compression debt and raises the later reuse of their theorems.

Our study has three primary limitations that can be addressed in future work. First, our comparison concerns only one release of AI-written proofs and the human projects built on the same library, so our results describe this release and not AI systems in general. Future work could apply the same measurements to other AI systems and to the libraries of other proof assistants. Second, the main theorems of AI authors are too new to have been called, so we do not observe whether these main theorems are called less often as predicted. The AI theorems may also be revised later, but at the rates of revision observed in Mathlib, revision would not close the gap in compression debt. Future work could follow these AI theorems over time, and test directly whether the main theorems with a higher compression debt are called less often. Third, the association between compression debt and being called is measured on the existing library and is not a causal effect. The null models rule out one alternative explanation, namely that the structure of the library alone produces the association, but they do not rule out others, such as differences in how general or important a theorem is, or whether a theorem is the final theorem of its pull request. Future work could test for a causal effect by comparing how often a theorem is called before and after the theorem is split into named lemmas.

Furthermore, the coordinates of compression we use here are not specific to mathematics. The four lengths (the written and unfolded lengths of a statement and of its proof) can be measured wherever dependencies are visible and correctness can be checked. For example, in research code the constructor of a model could take the place of a statement, the forward pass the place of a proof, and a shared model library the place of Mathlib. As the lengths we measure are counted in tokens, they depend on the language in which theorems are written, so future work could aim to define the compression coordinates from the structure of the dependency network alone, which would allow the coordinates to be compared across languages and fields. The coordinates, measured identically for every theorem in a library, can then provide a quantitative framework for assessing the organization of knowledge across a range of scientific fields.

\section{Methods}
\label{sec:methods}

\subsection{Samples of AI and human main theorems}
\label{sec:data}%
The AI sample is from OpenAI's October 2026 release of formal mathematics, whose theorems were produced autonomously by AI agents~\cite{openai2026}. We use the 192 main theorems that depend only on Mathlib, compiled with Lean v4.34.1 and Mathlib at commit \texttt{d13f23b} (Appendix~\ref{supp:s1}). The library sample comprises all 156,126 theorems in Mathlib at the same commit.

The sample of human projects is from a census of the public Lean repositories on GitHub, conducted and reported following the PRISMA 2020 guideline for systematic reviews~\cite{page2021} (Supplementary Table~\ref{tab:census}). We do not select projects individually, and each criterion keeps only what is required by the comparison with OpenAI's release. We include a project if: (i) the project is a Lean~4 project built on Mathlib, matching the language and library of the release; (ii) the goal of the project is a result from the mathematical research literature; and (iii) the project is led by humans (Appendix~\ref{supp:census}). We consider a project to be led by humans when (a) commits attributed to AI add no more than 5\% of the lines in the project's Lean files, (b) the README does not declare the code AI-written, and (c) the history does not show any bulk import.

 We screen for human-led, research-level projects using only repository metadata, without measuring how proofs are written. For both AI and human work, we count only documented main theorems with complete machine-checked proofs. Of the 255 eligible projects (Supplementary Table~\ref{tab:census}), 110 compile and contain at least one such theorem (317 theorems in total). To avoid relying on self-reported AI use, we form two human samples from these 110 projects, with and without an authorship filter on projects created from June 2025 onward (Supplementary Table~\ref{tab:samples}). The primary sample (51 projects, 110 theorems) keeps projects created before June 2025 and later projects led by verified professional mathematicians. For robustness checks, the full sample (110 projects, 317 theorems) removes this filter to include all 110 proved projects.

\subsection{Theorem lengths, coordinates of compression, and compression debt}
\label{sec:lengths}%
For a declaration $i$, $\abs{S_i}_\w$ and $\abs{P_i}_\w$ are the written lengths of its statement and proof (the latter defined in Eq.~\ref{eq:written}), while $\abs{S_i}_\un$ and $\abs{P_i}_\un$ are the unfolded lengths. We define the written length as the number of tokens as written, with each call to an earlier definition or lemma counted as 1 token. Meanwhile, we define the unfolded length as the number of tokens after each call is replaced recursively by the content of the definition or lemma that is called, down to the primitives of Lean's core library~\cite{aksenov2026}. (Content that is reached through several calls is counted only once in this process.) The identification of calls and the unfolding of statements and proofs are described in Appendix~\ref{supp:measure}.

To measure everything that an author writes for a main theorem, the written proof length of a main theorem $i$ includes the supporting lemmas and definitions that were written for the theorem and excludes the earlier theorems of the library. We define the written proof length as
\begin{equation}
\abs{P_i}_\w = \abs{P_i}_\mathrm{b} + \sum_{j\in\mathcal{R}(i)}\left(\abs{S_j}_\w + \abs{P_j}_\mathrm{b}\right),
\label{eq:written}
\end{equation}
where $\abs{P_i}_\mathrm{b}$ is the written length of the bare proof of $i$ (the proof of the declaration itself), $\mathcal{R}(i)$ is the set of declarations written for the main theorem $i$ that its proof depends on (directly or indirectly), and each declaration is counted once. We consider a declaration to be written for the main theorem $i$ if it comes from the same body of work as $i$ (i.e., OpenAI's release for an AI main theorem, the same project for a human main theorem, and the same commit for a Mathlib theorem).

We round every length with less than 1 token to 1, and compute the coordinates of Eq.~\ref{eq:coordinates} as
\begin{equation}
\begin{aligned}
C_i &= \ln\frac{\abs{S_i}_\un}{\abs{S_i}_\w},\\
T_i &= \ln\frac{\abs{P_i}_\un}{\abs{P_i}_\w},\\
D_i &= \ln\frac{\abs{P_i}_\w}{\abs{S_i}_\w}.
\end{aligned}
\label{eq:coordinates-i}
\end{equation}
We then compute the compression debt and the average of the three coordinates as
\begin{equation}
\delta_i = D_i - T_i,\qquad L_i = \tfrac{1}{3}\left(C_i + T_i + D_i\right).
\label{eq:debt-level}
\end{equation}
We note that technical compression $T_i$ can never be negative, because the unfolded proof contains every lemma written for the theorem, so the written proof length never exceeds the unfolded proof length.

\subsection{Association between compression debt and being called}
\label{sec:callers}%
For a Mathlib theorem $j$ and a group of authors $g$, we define the indicator $y_j^g$ as 1 if group $g$ calls theorem $j$ at least once, and 0 otherwise. We count calls separately for the three groups of authors. For AI authors, a call is a reference to a Mathlib theorem in the files of OpenAI's release. For human authors, a call is a reference to a Mathlib theorem within the 51 projects, only allowing calls to the theorems that had entered Mathlib by the version date of the project. (In both cases, calls to the declarations of the release or of the project itself are not counted.) For Mathlib contributors, a call is a reference to the theorem in a Mathlib commit that does not share any authors with the theorem, and commits that were assisted by AI are excluded.

To compare theorems that are similar in field and age, we sort the Mathlib theorems into bins $s(j)$ by field group and by the quarter in which each theorem entered Mathlib. We define five field groups (Analysis and Probability, Algebra and Number Theory, Combinatorics and Geometry, Logic and Computability, and Other). The field group is taken from the top-level area of the library for a Mathlib theorem, from the area of the release for an AI main theorem, and from the Mathematics Subject Classification (MSC) for a human project. 

The analysis of calls covers the 23,020 Mathlib theorems that entered the library before 25 August 2024, outside the porting period (Appendix~\ref{supp:s3}). For each group $g$, we fit a logistic regression with fixed effects for each bin,
\begin{equation}
\begin{aligned}
\logit\Pr\left(y_j^g=1\right) ={}& \alpha^g_{s(j)} + \beta_g\log_2\abs{P_j}_\w + \gamma_1^g\log_2\abs{P_j}_\un\\
&+ \gamma_2^g\log_2\abs{S_j}_\w,
\end{aligned}
\label{eq:logit}
\end{equation}
where $\exp(\beta_g)$ is the odds ratio of being called per doubling of written proof length, with written statement length and unfolded proof length held fixed. (The model with $\delta_j$ or with $D_j$ in place of $\log_2\abs{P_j}_\w$ is the same model, because $\delta_j=2\ln\abs{P_j}_\w-\ln\abs{S_j}_\w-\ln\abs{P_j}_\un$ and the other two lengths are held fixed. A doubling of the written proof length therefore raises $\delta_j$ by $2\ln 2$.) We also fit an unadjusted model for being called with only $\delta_j$ as a covariate. Robustness checks for this regression are described in Appendix~\ref{supp:assoc} (Supplementary Table~\ref{tab:assoc}). 

All null models keep the library acyclic, and we condense the non-trivial strongly connected components~\cite{tarjan1972} and order the nodes by a topological sort that gives priority to entry date~\cite{kahn1962}. The null models are therefore random directed acyclic graphs with a fixed order~\cite{karrer2009}. In the null model for calls, we replace the target of each call with a theorem drawn at random from the same field group, among the theorems that were available to the author at the time. We also fix the number of calls that each caller (i.e., a declaration for Mathlib contributors or a file for AI and human authors) makes to the theorems of the analysis, and the new targets of an individual caller are shuffled at random. (The theorems that are available to each group of authors are given in Appendix~\ref{supp:nulluse}.)

 We draw $n=1{,}000$ random graphs from the null model for calls, defining the one-sided empirical $p$ value as
\begin{equation}
p = \frac{r+1}{n+1},
\label{eq:pvalue}
\end{equation}
where $r$ is the number of random graphs whose statistic is at least as extreme as the observed statistic in the direction of the claim~\cite{north2002}. Before the runs, we fix the criterion that a result holds when $p<0.05$ with the claimed sign.

\subsection{Main theorems written and theorems called}
\label{sec:positions}%

To compare the compression debt of called theorems after adjustment for length, we regress $\delta_j$ on the two lengths (logarithms of the unfolded proof length and of the written statement length) over all Mathlib theorems by ordinary least squares with fixed effects for each bin,
\begin{equation}
\delta_j = a_{s(j)} + b_1\ln\abs{P_j}_\un + b_2\ln\abs{S_j}_\w + r_j,
\label{eq:residual}
\end{equation}
and keep the residual $r_j$.

For an AI main theorem or a human project $k$, we define the median compression debt of the theorems called as
\begin{equation}
u_k = \median_{j\in\mathcal{N}_k}\delta_j,
\label{eq:used}
\end{equation}
where $\mathcal{N}_k$ is the set of Mathlib theorems that $k$ calls, and the residual version of $u_k$ as the median of $r_j$ (Eq.~\ref{eq:residual}) over the same set. We compute confidence intervals with 2,000 replicates, in which AI main theorems and human projects are resampled. To compare AI authors and human authors with the same number of distinct theorems called, we draw AI main theorems in random order until the number of distinct Mathlib theorems that they call reaches the number called by human authors, repeating the draw 200 times.

The null models for the overlap between the theorems called by AI and human authors (Appendix~\ref{supp:overlap}) randomize which theorems are called. The main null model we use here, chosen before running the analysis, is the curveball algorithm applied within bins~\cite{strona2014,carstens2015}. The curveball algorithm shuffles the calls while keeping the number of calls made by each file and the number of calls received by each theorem fixed. For comparison, we also use an Erd\H{o}s--R\'enyi random graph, in which the same number of calls is placed at random within each bin. We draw 1,000 random graphs from each of these null models.

\subsection{Displacement between AI and human main theorems}
\label{sec:displacement}%

We compare the main theorems of AI authors (sample $A$) with the main theorems of human authors (sample $H$) only among main theorems that are similar in field and in statement length. Each bin $s$ holds the theorems of one field group that fall in the same third (lower, middle, or upper) of written statement length $\abs{S_i}_\w$, with the thirds computed over both samples together. When a bin has fewer than three main theorems from either sample, its field's bins are merged into a single bin. Each AI main theorem has a weight of 1, while the main theorems of a human project share a total weight of 1, such that every project is counted exactly once. We then define the displacement of a coordinate $x\in\{C,T,D,\delta,L\}$ as
\begin{equation}
\Delta x = \frac{\sum_{s\in\mathcal{S}}\pi_s\left[m_s^A(x) - m_s^H(x)\right]}{\sum_{s\in\mathcal{S}}\pi_s},
\label{eq:displacement}
\end{equation}
where $m_s^A(x)$ and $m_s^H(x)$ are the weighted medians of $x$ in bin $s$, $\mathcal{S}$ is the set of bins that contain main theorems from both samples, and $\pi_s$ is the share of the main theorems of AI authors that fall in bin $s$. The displacement is therefore the difference between the medians of the two samples within each bin, averaged over the bins with weights given by the number of AI main theorems in each bin. We compute confidence intervals as the 2.5th and 97.5th percentiles over 2,000 bootstrap replicates, in which each human project and each AI main theorem is resampled as a whole (in our robustness check, the AI main theorems of the same paper of the release are resampled together).

To compare the written proof lengths of main theorems that rest on the same amount of mathematical content, we fit a weighted least squares regression of $\ln\abs{P}_\w$ on an indicator variable for AI authors, with fixed effects for each field group and with $\ln\abs{S}_\un$ and $\ln\abs{P}_\un$ as covariates. Each sample has the same total weight, and the main theorems of a human project share the weight of the project. The exponential of the coefficient of the indicator is the ratio of written proof lengths, and we compute its confidence interval from 2,000 bootstrap replicates of human projects and AI main theorems.

\subsection{Revision of proofs}
\label{sec:methods-revise}
To compare a theorem of a human project with the same theorem in Mathlib, we match the declarations of each human project to the Mathlib theorems with the same full name, and keep the theorems that enter Mathlib after the commit of the project. We keep the 195 theorems whose written statement length differs by less than a factor of 2 between the two versions, so that the two versions state the same theorem. We measure both proof lengths in the same way, counting the bare proof together with the helper lemmas in the same file that only the proof of interest calls. We also compare only written lengths, because the unfolded lengths change with the version of Mathlib even when the text of a proof does not change. For the same reason, we convert a change in proof length into a change in compression debt with $\delta=2\ln\abs{P}_\w-\ln\abs{S}_\w-\ln\abs{P}_\un$ while holding the written statement length and the unfolded proof length fixed, so that a proof that becomes shorter by a factor $r$ lowers $\delta$ by $2\ln(1/r)$. The confidence intervals come from resampling projects.

To follow Mathlib theorems over time, we identify the source of each theorem from the history of Mathlib at six time points, namely at the time of the commit introducing the theorem, at the last commit before 23 days (the age of the OpenAI release at the time of analysis), 6 months, one year, and two years after entry, as well as at the Mathlib version that we measure. We count tokens with the same tokenizer as for the written lengths, and split each declaration into statement and bare proof. We keep the 21,009 Mathlib theorems of the analysis of calls (out of a total of 23,020) that are found at every time period and have a non-empty bare proof (Appendix~\ref{supp:tracking}), and resample the commits that introduce these theorems. For OpenAI's release, we count every theorem's tokens with the same tokenizer at the commit that added the theorem and at the latest commit of the release.

\section{Data availability}
\label{sec:data-availability}
All data used in this study are openly available online and can be retrieved using the scripts provided at \url{https://github.com/sunshineharry/compression-debt}.

\section{Code availability}
\label{sec:code-availability}
All analyses used in this study are openly available at \url{https://github.com/sunshineharry/compression-debt}. The released code recomputes every result from a single set of pinned commits.

\section{Author contributions}

Y.H. conceived and led the project, and designed the measures and the analyses. H.J. and Y.H. developed the Lean compilation and measurement pipeline, which A.K. reorganized and revised. J.J. and X.Z. contributed to the conceptual development of the study and the interpretation of the results. A.K. supervised the study and revised the manuscript. All authors reviewed and approved the final manuscript.\\

\section{Competing interests}
\label{sec:competing}
The authors declare no competing interests.



\begin{thebibliography}{10}
\expandafter\ifx\csname url\endcsname\relax
 \def\url#1{\texttt{#1}}\fi
\expandafter\ifx\csname urlprefix\endcsname\relax\def\urlprefix{URL }\fi

\bibitem{chaitin2006}
G.~Chaitin, The limits of reason. \textit{Scientific American} \textbf{294}, 74 (2006).

\bibitem{thurston1994}
W.~P. Thurston, On proof and progress in mathematics. \textit{Bulletin of the American Mathematical Society} \textbf{30}, 161 (1994).

\bibitem{jones2009}
B.~F. Jones, The burden of knowledge and the ``death of the renaissance man'': is innovation getting harder? \textit{Review of Economic Studies} \textbf{76}, 283 (2009).

\bibitem{kusumegi2025}
K.~Kusumegi, X.~Yang, P.~Ginsparg, M.~de~Vaan, T.~Stuart, and Y.~Yin, Scientific production in the era of large language models. \textit{Science} \textbf{390}, 1240 (2025).

\bibitem{avigad2026age}
J.~Avigad, Mathematicians in the age of {AI} (2026). ArXiv:2603.03684.

\bibitem{avigad2026formalize}
J.~Avigad, K.~Buzzard, J.~Commelin, R.~Degenne, K.~Morrison, O.~Nash, and A.~Topaz, How to formalize all of mathematics (2026). Xena blog, 16 October 2026, \url{https://xenaproject.wordpress.com/2026/10/16/how-to-formalize-all-of-mathematics/}.

\bibitem{kallel2026}
M.~Kallel and M.~El~Louadi, Verification abundance, adjudication scarcity: what happens to mathematical knowledge when proof checking becomes free (2026). ArXiv:2608.28997.

\bibitem{li2026}
X.~Li, N.~Peng, S.~Severini, and P.~Shafto, The network structure of {M}athlib (2026). ArXiv:2604.24797.

\bibitem{openai2026}
{OpenAI}, openai/math: machine-written formal mathematics in {L}ean (2026). \url{https://github.com/openai/math}.

\bibitem{delrio2024}
R.~M. del Rio-Chanona, N.~Laurentsyeva, and J.~Wachs, Large language models reduce public knowledge sharing on online {Q\&A} platforms. \textit{PNAS Nexus} \textbf{3}, pgae400 (2024).

\bibitem{lyu2025}
L.~Lyu, J.~Siderius, H.~Li, D.~Acemoglu, D.~Huttenlocher, and A.~Ozdaglar, Wikipedia contributions in the wake of {ChatGPT}. In \textit{Companion Proceedings of the ACM Web Conference 2025}, pp. 1176--1179 (2025).

\bibitem{he2025}
H.~He, C.~Miller, S.~Agarwal, C.~K{\"a}stner, and B.~Vasilescu, Speed at the cost of quality: how {C}ursor {AI} increases short-term velocity and long-term complexity in open-source projects (2025). ArXiv:2511.04427.

\bibitem{hao2026}
Q.~Hao, F.~Xu, Y.~Li, and J.~Evans, Artificial intelligence tools expand scientists' impact but contract science's focus. \textit{Nature} \textbf{649}, 1237 (2026).

\bibitem{aksenov2026}
V.~Aksenov, E.~Bodnia, M.~H. Freedman, and M.~Mulligan, Compression is all you need: modeling mathematics (2026). ArXiv:2603.20396.

\bibitem{aryal2026}
S.~R. Aryal, Studying proof data with proof theory: the case of {AI}-generated mathematics (2026). Report, 18 October 2026, \url{https://github.com/safsom/math-ai-projects}.

\bibitem{dedeo2026proofs}
S.~DeDeo, Proofs for now and proofs for later: the amortization horizon of human and artificial reasoning in {L}ean (2026). Working paper, 2 August 2026, \url{https://github.com/simon-dedeo/ai-math-ept}.

\bibitem{uzzi2013}
B.~Uzzi, S.~Mukherjee, M.~Stringer, and B.~Jones, Atypical combinations and scientific impact. \textit{Science} \textbf{342}, 468 (2013).

\bibitem{meng2024}
X.~Meng, O.~Varol, and A.-L. Barab{\'a}si, Hidden citations obscure true impact in science. \textit{PNAS Nexus} \textbf{3}, pgae155 (2024).

\bibitem{rissanen1978}
J.~Rissanen, Modeling by shortest data description. \textit{Automatica} \textbf{14}(5), 465--471 (1978).

\bibitem{dedeo2024hard}
S.~DeDeo, Hard proofs and good reasons (2024). ArXiv:2410.18994.

\bibitem{dedeo2024aleph}
S.~DeDeo, {AlephZero} and mathematical experience. \textit{Bulletin of the American Mathematical Society} \textbf{61}, 375 (2024).

\bibitem{page2021}
M.~J. Page, J.~E. McKenzie, P.~M. Bossuyt, I.~Boutron, T.~C. Hoffmann, C.~D. Mulrow, L.~Shamseer, J.~M. Tetzlaff, E.~A. Akl, S.~E. Brennan, R.~Chou, J.~Glanville, J.~M. Grimshaw, A.~Hr{\'o}bjartsson, M.~M. Lalu, T.~Li, E.~W. Loder, E.~Mayo-Wilson, S.~McDonald, L.~A. McGuinness, L.~A. Stewart, J.~Thomas, A.~C. Tricco, V.~A. Welch, P.~Whiting, and D.~Moher, The {PRISMA} 2020 statement: an updated guideline for reporting systematic reviews. \textit{BMJ} \textbf{372}, n71 (2021).

\bibitem{tarjan1972}
R.~Tarjan, Depth-first search and linear graph algorithms. \textit{SIAM Journal on Computing} \textbf{1}, 146 (1972).

\bibitem{kahn1962}
A.~B. Kahn, Topological sorting of large networks. \textit{Communications of the ACM} \textbf{5}, 558 (1962).

\bibitem{karrer2009}
B.~Karrer and M.~E.~J. Newman, Random graph models for directed acyclic networks. \textit{Physical Review E} \textbf{80}, 046110 (2009).

\bibitem{north2002}
B.~V. North, D.~Curtis, and P.~C. Sham, A note on the calculation of empirical {P} values from {M}onte {C}arlo procedures. \textit{American Journal of Human Genetics} \textbf{71}, 439 (2002).

\bibitem{strona2014}
G.~Strona, D.~Nappo, F.~Boccacci, S.~Fattorini, and J.~San-Miguel-Ayanz, A fast and unbiased procedure to randomize ecological binary matrices with fixed row and column totals. \textit{Nature Communications} \textbf{5}, 4114 (2014).

\bibitem{carstens2015}
C.~J. Carstens, Proof of uniform sampling of binary matrices with fixed row sums and column sums for the fast {C}urveball algorithm. \textit{Physical Review E} \textbf{91}, 042812 (2015).

\bibitem{dunn1961}
O.~J. Dunn, Multiple comparisons among means. \textit{Journal of the American Statistical Association} \textbf{56}, 52 (1961).

\end{thebibliography}

\clearpage
\onecolumngrid

\section*{Supplementary Information}
\setcounter{suppsection}{0}
\setcounter{equation}{0}
\renewcommand{\theequation}{S\arabic{equation}}
\renewcommand{\theHequation}{S\arabic{equation}}
\setcounter{table}{0}
\renewcommand{\thetable}{S\arabic{table}}
\renewcommand{\theHtable}{S\arabic{table}}
\setcounter{figure}{0}
\renewcommand{\thefigure}{S\arabic{figure}}
\renewcommand{\theHfigure}{S\arabic{figure}}

\suppsection{Samples of AI and human main theorems}{supp:s1}

Of the 200 main theorems listed in the catalogue of OpenAI's release, we use the 192 main theorems that depend only on Mathlib (the other eight also depend on other libraries). In Mathlib, a helper lemma that is called by only one declaration within the same file and within the proof of the declaration is not counted as a theorem of its own, which leaves 156,126 Mathlib theorems with complete proofs.

Supplementary Table~\ref{tab:samples} summarizes the AI sample, the two human samples, and the Mathlib theorems used in the comparisons, with the median lengths and coordinates for each.

\begin{table*}[!htbp]
\centering
\caption{Samples used in the analyses of the study.}
\label{tab:samples}
\begin{threeparttable}
\CompactTableSetup
\begin{tabular}{@{}l r r r r r r r l@{}}
\toprule
\textbf{Sample} & \textbf{Projects} & \textbf{Main theorems} & \textbf{Fields} & $\abs{S}_\w$ & $\abs{P}_\w$ & $D$ & $T$ & $\delta$ \\
\midrule
AI authors (OpenAI's release) & --- & 192 & 4 & 31 & 144,708 & 8.60 & 2.06 & 6.59 (4.46, 8.82) \\
Human authors, primary sample & 51 & 110 & 4 & 30 & 8,748 & 5.24 & 2.80 & 2.95 (0.01, 4.56) \\
Human authors, full sample & 110 & 317 & 4 & 38 & 8,870 & 5.24 & 3.41 & 2.07 ($-0.76$, 4.46) \\
Mathlib theorems & --- & 156,126 & 5 & 25 & 45 & 0.59 & 4.93 & $-4.74$ ($-6.37$, $-2.39$) \\
\bottomrule
\end{tabular}
\begin{tablenotes}[flushleft]
\footnotesize
\item Lengths are in tokens and coordinates are in natural-log units. Medians of human samples weight each project equally, and parentheses give the 25th and 75th percentiles. $\abs{P}_\w$ is the written proof length, including the lemmas written for the theorem (Eq.~\ref{eq:written}).
\end{tablenotes}
\end{threeparttable}
\end{table*}

\suppsub{Census of human-led Lean projects}{supp:census}

Supplementary Table~\ref{tab:census} gives the number of repositories at each stage of the census of public Lean repositories described in the Methods, reported following the PRISMA 2020 guideline~\cite{page2021}. Criterion (i) keeps only Lean~4 projects built on Mathlib, matching the language and library of OpenAI's release. Criterion (ii) excludes textbooks and courses, competition problems, infrastructure libraries, program verification, and claims that have not been accepted. (For criterion (iii), a repository shows bulk import if a single commit adds more than half of its code, or if the repository was created after June 2025 and adds more than 200 lines per day on average.) We screen more than 26,000 GitHub repositories with Lean code (27 October 2026). DeepSeek-V4.1-Flash runs the initial screening procedure, and manual review of the candidates kept in this process yields 255 eligible projects (Supplementary Table~\ref{tab:census}). Projects in the primary sample created from June 2025 onward are measured before any AI-attributed commit.

\begin{table*}[!htbp]
\centering
\caption{Census of human-led Lean projects on GitHub, following PRISMA 2020~\cite{page2021}. Counts are repositories down to the census and projects below the census.}
\label{tab:census}
\begin{threeparttable}
\CompactTableSetup
\setlength{\tabcolsep}{5pt}
\begin{tabular}{@{}p{6.6cm} r p{8.4cm}@{}}
\toprule
\textbf{Step} & \textbf{Remaining} & \textbf{Excluded} \\
\midrule
\multicolumn{3}{@{}l}{Identification} \\
\quad GitHub search, language Lean & 20,126 & \\
\quad README mentions a blueprint or Mathlib & 6,379 & \\
\quad Seven public lists & 2,681 & \\
\quad Frame after removing duplicates & 26,602 & \\
\multicolumn{3}{@{}l}{Screening} \\
\quad Lean 4 with Mathlib & 13,232 & 13,370 other language or library \\
\multicolumn{3}{@{}l}{Eligibility} \\
\quad Research level and led by humans & 255 & 7,860 not research level; 3,984 bulk import; 1,016 AI attribution above 5\%; 117 README declares AI \\
\multicolumn{3}{@{}l}{Inclusion} \\
\quad Measured at the chosen version & 237 & 4 no toolchain file; 9 build failure; 4 no measurable declarations; 1 machine-generated \\
\quad Full sample, with a proved main theorem & 110 & 72 unfinished goals or definitions; 55 no stated goal \\
\quad Primary sample, time and authorship criteria & 51 & 59 created after May 2025 without a verified professional mathematician as lead \\
\bottomrule
\end{tabular}
\end{threeparttable}
\end{table*}

\clearpage
\suppsection{Theorem lengths, coordinates of compression, and compression debt}{supp:s2}
\suppsub{Basis formed by the three coordinates}{supp:basis}

\suppsubsub{Three independent log ratios}{supp:basis-ratios}

The logarithms of the four lengths $\abs{S}_\w$, $\abs{S}_\un$, $\abs{P}_\w$, and $\abs{P}_\un$ change by the same constant when the unit of length changes, as multiplying every length by a factor $e^{c}$ gives
\begin{equation}
\ln\abs{X}\;\rightarrow\;\ln\abs{X}+c\quad\text{for every } \abs{X}\in\{\abs{S}_\w,\abs{S}_\un,\abs{P}_\w,\abs{P}_\un\}.
\label{eq:supp-unit}
\end{equation}
Consequently, only the differences between these logarithms, i.e., the logarithms of ratios of two lengths, are unaffected by the unit, and the four lengths give three independent log ratios. The coordinates $C$, $T$, and $D$ of Eq.~\ref{eq:coordinates} are three such log ratios with no linear identity among them, so the three coordinates form a basis of the space of these log ratios. Every other log ratio is thus a linear combination of the three coordinates, for example, the ratio of the unfolded proof length to the unfolded statement length (the diagonal of the square in Fig.~\ref{fig:overview}(B)) is given by
\begin{equation}
\ln\frac{\abs{P}_\un}{\abs{S}_\un}=\ln\frac{\abs{P}_\un}{\abs{P}_\w}+\ln\frac{\abs{P}_\w}{\abs{S}_\w}-\ln\frac{\abs{S}_\un}{\abs{S}_\w}=T+D-C.
\label{eq:supp-diagonal}
\end{equation}

\suppsubsub{Average of the coordinates and position in the plane}{supp:basis-plane}

\begin{figure*}[!ht]
\centering
\includegraphics[width=\textwidth]{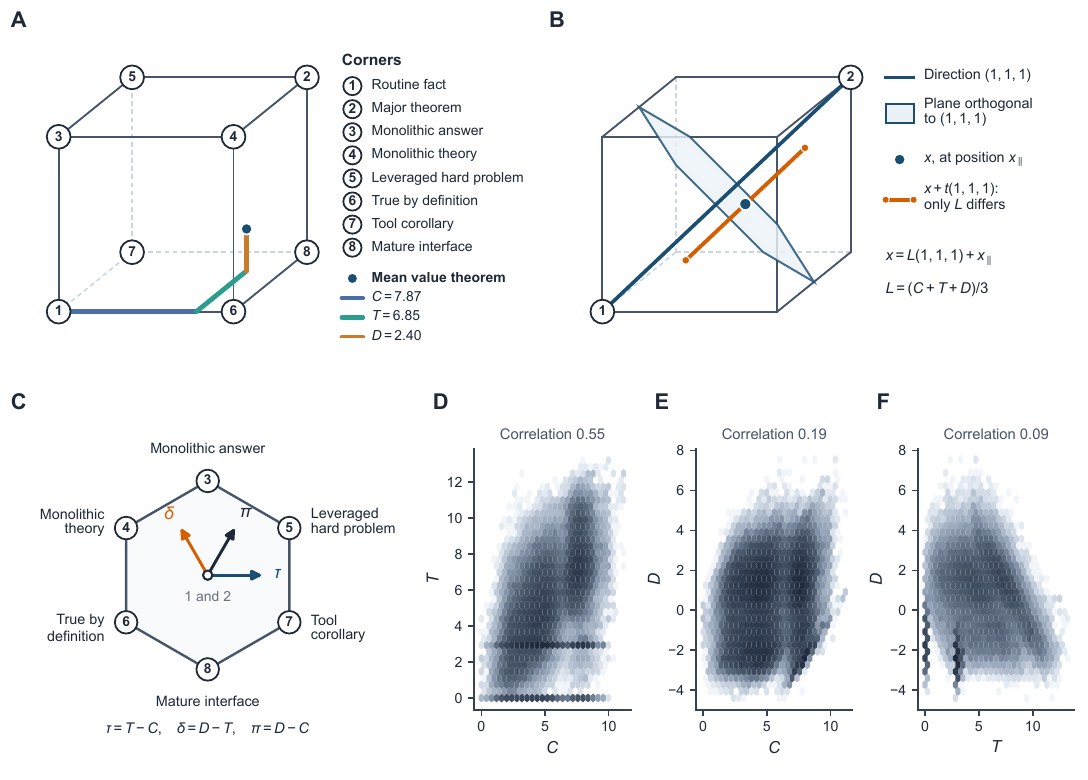}
\caption{\textbf{The three coordinates of compression.} (A) Each theorem is a point $x=(C,T,D)$ in a cube whose corners correspond to different kinds of theorems (Supplementary Table~\ref{tab:corners}). The mean value theorem sits at $(7.87, 6.85, 2.40)$, and the three colored segments give its coordinates. (B) Separation of the size of a theorem from the balance among its coordinates, by writing $x=L(1,1,1)+x_\parallel$, where $L=(C+T+D)/3$ is the average and $x_\parallel$ is the position in the plane orthogonal to $(1,1,1)$. The orange line gives the theorems $x+t(1,1,1)$ that differ from $x$ only in $L$. (C) In this plane, the directions $\tau=T-C$, $\delta=D-T$, and $\pi=D-C=\tau+\delta$ span a hexagon whose vertices are the six corners of the cube other than the routine fact and the major theorem, which both project to the center. (D) - (F) Joint distributions of the pairs of coordinates over the theorems of Mathlib, with the shade of a cell giving the number of theorems on a log scale.}
\label{fig:axes}
\end{figure*}

To separate the average of the three coordinates of a theorem from the differences between them, we write the point $x=(C,T,D)$ as
\begin{equation}
x=L\,(1,1,1)+x_\parallel,\qquad L=\tfrac{1}{3}\,(C+T+D),
\label{eq:supp-level}
\end{equation}
where $L$ is the average of the three coordinates and $x_\parallel$ is the position in the plane orthogonal to $(1,1,1)$. We then define three directions in this plane as
\begin{equation}
\tau=T-C,\qquad \delta=D-T,\qquad \pi=D-C=\tau+\delta.
\label{eq:supp-directions}
\end{equation}
These directions are unchanged when the same constant is added to $C$, $T$, and $D$, so they depend only on $x_\parallel$, and any two of the three directions determine the position in the plane (Supplementary Fig.~\ref{fig:axes}(B) and (C)).

Supplementary Table~\ref{tab:corners} lists the kinds of theorems at the eight corners of the cube of Supplementary Fig.~\ref{fig:axes}(A). Routine facts and major theorems differ only in the average $L$, so both project to the center of the hexagon of Supplementary Fig.~\ref{fig:axes}(C), while the other six corners are the vertices of the hexagon. The compression debt $\delta$ is largest at the corners corresponding to monolithic answers and monolithic theories (where $D$ is high and $T$ is low), and smallest at the corners corresponding to tool corollaries and mature interfaces (where $D$ is low and $T$ is high).

\begin{table*}[!htbp]
\centering
\caption{Kinds of theorems at the eight corners of the cube of Supplementary Fig.~\ref{fig:axes}(A), with an example of each from Mathlib.}
\label{tab:corners}
\begin{threeparttable}
\CompactTableSetup
\begin{tabular}{@{}c l c c c >{\raggedright\arraybackslash}p{0.31\textwidth} >{\raggedright\arraybackslash}p{0.235\textwidth}@{}}
\toprule
 & \textbf{Kind} & $C$ & $T$ & $D$ & \textbf{Interpretation} & \textbf{Example in Mathlib $(C,T,D)$} \\
\midrule
1 & Routine fact & low & low & low & Plain statement with a short proof that needs little earlier material (center of the hexagon) & An infinite set is not finite, \texttt{Set.Infinite.not\_finite} $(2.1, 0.0, -1.9)$ \\ \\
2 & Major theorem & high & high & high & Statement about developed definitions, with a long proof that still delegates most of the argument to lemmas (center of the hexagon) & A compact set of a metric space is bounded, \texttt{IsCompact.isBounded} $(8.3, 7.2, 1.9)$ \\ \\
3 & Monolithic answer & low & low & high & Plain statement with a long proof that calls few lemmas (vertex, largest $\delta$) & The number of subsets of size $k$ is a binomial coefficient, \texttt{Multiset.card\_powersetCard} $(3.3, 1.9, 2.7)$ \\ \\
4 & Monolithic theory & high & low & high & Statement about developed definitions, proved at length with little help from lemmas (vertex, largest $\delta$) & $\pi>3.14159265358979323846$, proved by direct computation, \texttt{Real.pi\_gt\_d20} $(9.6, 0.0, 3.9)$ \\ \\
5 & Leveraged hard problem & low & high & high & Plain statement whose proof is long as written and also rests on deep lemmas (vertex) & Every well-founded relation extends to a well-order, \texttt{WellFounded.exists\_well\_order\_ge} $(3.2, 7.6, 1.7)$ \\ \\
6 & True by definition & high & low & low & Statement about developed definitions that follows almost directly from them (vertex) & A Cauchy sequence satisfies the Cauchy condition, \texttt{CauSeq.cauchy} $(7.4, 2.1, -2.5)$ \\ \\
7 & Tool corollary & low & high & low & Plain statement proved in one line by calling a strong lemma (vertex, smallest $\delta$) & Zorn's lemma for sets ordered by inclusion, from the general lemma, \texttt{zorn\_subset} $(1.6, 7.0, -2.5)$ \\ \\
8 & Mature interface & high & high & low & Statement about developed definitions proved in one line from the lemmas of a developed theory (vertex, smallest $\delta$) & The square root of a prime is irrational, \texttt{Nat.Prime.irrational\_sqrt} $(8.2, 10.8, -1.7)$ \\
\bottomrule
\end{tabular}
\begin{tablenotes}[flushleft]
\footnotesize
\item $C$, $T$, and $D$ are conceptual, technical, and deductive compression, and $\delta=D-T$ is the compression debt. The numbers in the first column label the corners in Supplementary Fig.~\ref{fig:axes}(A) and (C), and neighboring vertices of the hexagon differ in one coordinate. Each example lies in the lowest quarter (low) or the highest quarter (high) of the Mathlib theorems on each of the three coordinates.
\end{tablenotes}
\end{threeparttable}
\end{table*}

\suppsubsub{Correlations among the coordinates}{supp:basis-correlations}

Supplementary Fig.~\ref{fig:axes}(D) - (F) show the joint distributions of the three pairs of coordinates over the Mathlib theorems, with Pearson correlations of 0.55 between $C$ and $T$, 0.19 between $C$ and $D$, and 0.09 between $T$ and $D$. The coordinates $C$ and $T$ are therefore the most strongly related pair, while $D$ is nearly uncorrelated with $T$. Within bins of field and entry period, the correlations are 0.43, 0.17, and 0.06, so the correlation between $C$ and $T$ is not explained by the field or the age of a theorem. One possible cause for these correlations is the depth of a theorem, i.e., its number of layers of definitional nesting~\cite{aksenov2026}, since a statement about deeply nested definitions is usually proved with lemmas about the same definitions. In any case, the correlations among these three compression measures are relatively weak in practice.

\clearpage
\suppsub{Short statements with long proofs}{supp:short}

\begin{figure*}[!ht]
\centering
\includegraphics{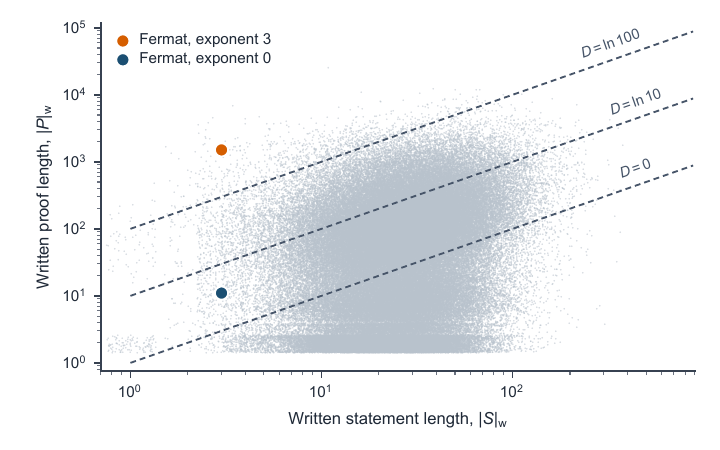}
\caption{\textbf{Written lengths of statements and proofs in Mathlib.} Written proof length (including the lemmas written for the theorem) as a function of written statement length. Gray points give the theorems of Mathlib, with integer lengths jittered so that the cloud is visible. On these log axes, deductive compression $D$ is the vertical distance from the line $D=0$. Dashed lines mark $D=0$, $\ln 10$, and $\ln 100$, while the orange and blue points mark Fermat's Last Theorem for exponent 3 and for exponent 0 (whose statements both have 3 tokens).}
\label{fig:short}
\end{figure*}

Written statement length is weakly associated with written proof length. For example, Fermat's Last Theorem for exponent 3 and its trivial case for exponent 0 both have statements of 3 tokens, while their proofs (counted with the lemmas written for them) have 1,506 and 11 tokens. The deductive compression measure then gives $D=\ln(1{,}506/3)=6.2$ and $D=\ln(11/3)=1.3$, so the deductive compression of the two theorems differs by 4.9 for the same statement length (Supplementary Fig.~\ref{fig:short}). For comparison, the median Mathlib theorem has a statement of 25 tokens, a written proof of 45 tokens, and a deductive compression of 0.59 (Supplementary Table~\ref{tab:samples}). Supplementary Fig.~\ref{fig:short} shows the weak relationship between written proof length and written statement length, with reference lines at different values of the deductive compression $D$.

\suppsub{Measurement of calls and unfolding}{supp:measure}

We identify calls with the index that Lean produces when it compiles each file (the \texttt{.ilean} file), which records the declaration pointed to by each reference in the source. (We count only the calls that the author wrote directly in the source, not the calls that Lean inserts automatically.) Some notation in statements, however, does not leave any entry in this index. For the unfolded statement length $\abs{S}_\un$, we therefore also count the constants in the type expression of Lean's kernel. Meanwhile, for the unfolded proof length $\abs{P}_\un$, the written proof length $\abs{P}_\w$, and the analyses of calls, we count only the references that the author wrote in the source. Declarations that Lean generates without a source name (such as \texttt{to\_additive} copies) are not among the Mathlib theorems that we analyze. When a statement or a proof that calls such a declaration is unfolded, we take the calls of the declaration from the kernel term.

\suppsection{Association between compression debt and being called}{supp:s3}

 The analysis of calls covers the 23,020 Mathlib theorems that entered before 25 August 2024, excluding the period in which Mathlib was ported from Lean~3 to Lean~4. This date is the 25th percentile of the version dates of the human projects, so that at least 75\% of the human projects could call every theorem of the analysis. The period in which Mathlib was ported from Lean~3 (October 2022 to July 2023) forms a single bin, and all theorems that entered before the porting period form another bin. We compute confidence intervals with 2,000 bootstrap replicates, in which the commits that introduce the theorems are resampled.

\suppsub{Acyclic reuse null model}{supp:nulluse}

To test whether the structure of the library alone produces the association between compression debt and reuse (i.e., being called in later work), we compare the observed odds ratios with a null model that keeps the library acyclic (described in detail in the Methods). In brief, we replace the target of each call with a theorem drawn at random from the same field group, among the theorems that were available to the author at the time, and we fix the number of calls made by each declaration. We draw 1,000 random graphs and fit the logistic regression of Eq.~\ref{eq:logit} to each graph. For Mathlib contributors, the available theorems are the theorems that come earlier in the library order and do not share any author with the caller. For a human project, the available theorems are the theorems that had entered Mathlib by the version date of the project. And for AI authors, all 23,020 theorems of the analysis are available, because OpenAI's release is built on a version of Mathlib that contains all of these.

The observed odds ratios of being called per doubling of written proof length are 0.93 for Mathlib contributors, 0.94 for AI authors, and 0.88 for human authors (Eq.~\ref{eq:logit}), while the same odds ratios in the null graphs average 1.03, 1.00, and 1.00, with 95\% ranges of $[1.01, 1.04]$, $[0.97, 1.03]$, and $[0.98, 1.02]$ (Fig.~\ref{fig:callers}(B)). None of 1,000 random acyclic graphs reproduces the observed odds ratio for any group ($p\leq 0.001$ by Eq.~\ref{eq:pvalue}), and the same holds for the unadjusted model and for null graphs in which each call is redrawn within the same Mathlib directory (the first three parts of the module name, e.g., \texttt{Mathlib.Analysis.Calculus}), indicating that the structure of the library alone does not produce the association between compression debt and reuse.

\clearpage
\suppsub{Robustness of the association with reuse}{supp:assoc}

Supplementary Table~\ref{tab:assoc} gives the odds ratio of being called per doubling of written proof length (Eq.~\ref{eq:logit}) under alternative specifications: (1) holding fixed the role of a theorem, (2) removing the simplification lemmas, (3) keeping only the theorems whose lines have not changed since they entered Mathlib, and (4) using all theorems outside the porting period all leave the odds ratios below 1 for all groups of authors. The bare proof length of a theorem, without the supporting lemmas that enter Mathlib in the same commit, is not associated with fewer calls for any group of authors. When the supporting lemmas are instead taken from the last commit that changed the line with the name of a theorem, the association weakens for all three groups of authors, so the association depends on the commit to which supporting lemmas are assigned.

\begin{figure*}[!ht]
\centering
\includegraphics[width=\textwidth]{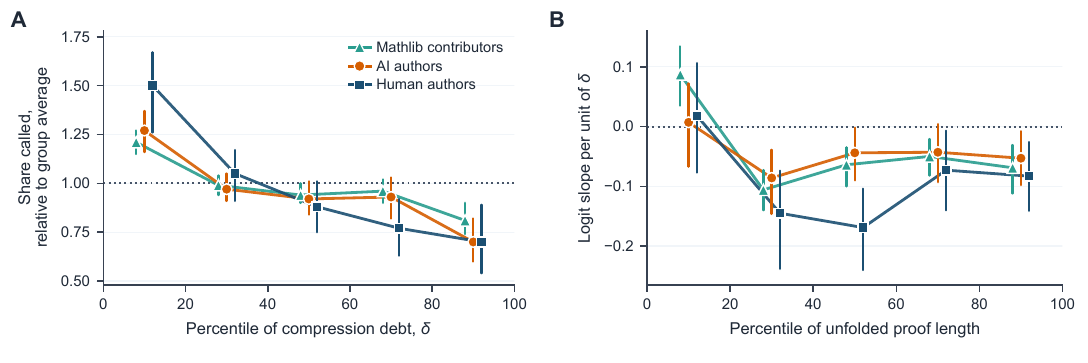}
\caption{\textbf{Association between compression debt and being called, by percentile of compression debt and unfolded proof length.} (A) Fraction of Mathlib theorems in each bin of 20 percentiles of the compression debt $\delta$ that a group calls, divided by the fraction that the group calls over all bins. The results are plotted at the center of each bin, with the mix of fields and entry periods held at its overall value in every bin. The dotted line marks a ratio of 1. (B) Slope of a logistic regression of being called versus $\delta$ (per unit of $\delta$) within each bin of 20 percentiles of unfolded proof length. Results are plotted at the center of the bin, with fixed effects for each bin of field and entry period. The dotted line marks a slope of 0, and bars give 95\% confidence intervals in both panels.}
\label{fig:quint}
\end{figure*}

The association also does not depend on the length of a proof, as within each bin of 20 percentiles of unfolded proof length, the slope of $\delta$ is negative for every group of authors (above the 20th percentile), and zero or positive among the shortest 20\% of theorems (Supplementary Fig.~\ref{fig:quint}(B)).

\begin{table*}[!htbp]
\centering
\caption{Odds ratio of being called, per doubling of written proof length, under alternative model specifications.}
\label{tab:assoc}
\begin{threeparttable}
\CompactTableSetup
\begin{tabular}{@{}l r l l l@{}}
\toprule
\textbf{Specification} & \textbf{Theorems} & \textbf{Mathlib contributors} & \textbf{AI authors} & \textbf{Human authors} \\
\midrule
Baseline (Fig.~\ref{fig:callers}(B)) & 23,020 & 0.93 $[0.91, 0.96]$ & 0.94 $[0.91, 0.97]$ & 0.88 $[0.84, 0.92]$ \\
Role of the theorem also fixed & 23,020 & 0.92 $[0.90, 0.95]$ & 0.94 $[0.90, 0.97]$ & 0.88 $[0.84, 0.92]$ \\
Simplification lemmas removed & 16,873 & 0.91 $[0.89, 0.94]$ & 0.94 $[0.90, 0.97]$ & 0.86 $[0.81, 0.91]$ \\
Theorems unchanged since entry & 8,008 & 0.93 $[0.89, 0.96]$ & 0.93 $[0.88, 0.99]$ & 0.86 $[0.79, 0.94]$ \\
All entry dates outside the porting period & 85,370 & 0.95 $[0.93, 0.96]$ & 0.94 $[0.92, 0.96]$ & --- \\
Bare proof length only & 23,020 & 1.09 $[1.06, 1.13]$ & 1.01 $[0.98, 1.05]$ & 0.96 $[0.90, 1.02]$ \\
Supporting lemmas from the last edit & 23,020 & 0.97 $[0.95, 1.00]$ & 0.96 $[0.93, 0.99]$ & 0.93 $[0.88, 0.97]$ \\
\bottomrule
\end{tabular}
\begin{tablenotes}[flushleft]
\footnotesize
\item Every specification holds written statement length and unfolded proof length fixed and has fixed effects for field and entry period. Brackets give 95\% confidence intervals from 2,000 bootstrap replicates of the commits that introduce the theorems. The role of a theorem is given by five indicators (a simplification lemma, the keyword \texttt{lemma}, an instance, a name that describes an identity, and the logarithm of the number of calls in the statement). The human projects can call only the theorems that entered Mathlib by their version dates, so the row with all entry dates is not computed for human authors. In the last row, a theorem's supporting lemmas are those found in the last commit that changed the line with the theorem's name.
\end{tablenotes}
\end{threeparttable}
\end{table*}

\clearpage
\suppsection{Theorems called by AI and human authors}{supp:s4}
\suppsub{Overlap in the theorems called by AI and human authors}{supp:overlap}

We define the overlap as the share of the Mathlib theorems called by human authors that are also called by AI authors. Because OpenAI's release is larger than the human sample and calls more theorems, we compute the overlap for a random subsample of OpenAI's release that calls as many distinct theorems as human authors (Methods). We find that AI authors and human authors share a core of the library, as 35.9\% $[34.2, 37.8]$ of the Mathlib theorems that human authors call are also called by the subsample of OpenAI's release (brackets give the 95\% confidence interval). (In comparison, the overlap would be 8.3\% if AI and human authors called theorems independently within bins, see Supplementary Fig.~\ref{fig:overlap}.)

However, the overlap is lower than under the null models that preserve the popularity of each theorem. The curveball algorithm applied within bins~\cite{strona2014,carstens2015}, which is our main null model, gives an overlap of 71.6\%. For comparison, an Erd\H{o}s--R\'enyi random graph, in which the same number of calls is placed at random within each bin, gives an overlap of 50.3\% (Supplementary Fig.~\ref{fig:overlap}). These two baselines answer different questions, with the curveball randomization fixing how often each theorem is called by the two groups combined, but treating the files of one project as interchangeable, spreading the repeated calls of one project across the files of AI authors. We check the convergence of the curveball chains against the Monte Carlo error with a Bonferroni correction~\cite{dunn1961}.

The overlap also depends on the total number of files that call a theorem. Among the theorems called by 2 to 3 files, 76\% of the calls are from one project, with shares of 65\% for 4 to 8 files and 40\% for 9 or more files. Consequently, the curveball randomization gives a larger overlap than the observed overlap in each of these classes, because it assigns part of the repeated calls of one project to AI authors.

\begin{figure*}[!ht]
\centering
\includegraphics{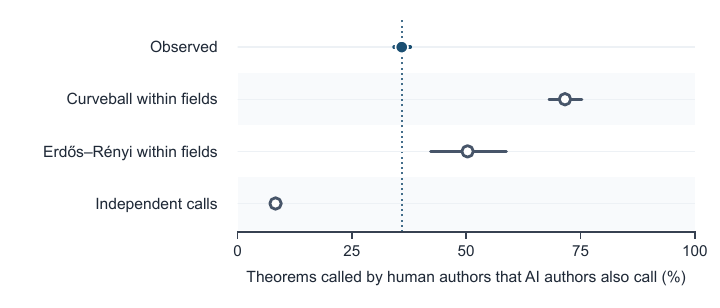}
\caption{\textbf{Overlap in the theorems called, observed and under null models.} Share of the theorems called by human authors that are also called by a subsample of OpenAI's release of equal size. The observed share (filled circle) and share under each null model (open circles) are shown, with bars giving 95\% ranges and the dotted line marking the observed share.}
\label{fig:overlap}
\end{figure*}

\clearpage
\suppsub{Concentration of calls}{supp:concentration}

We next examine how concentrated the calls of each group are on a few theorems. For each group, we rank the theorems that the group calls from the most called to the least called, and compute the share of the calls that go to the top-ranked theorems (with calls counted in number of files). The calls from AI authors are more concentrated than the calls from human authors, as the top 1\% of theorems receive 27.1\% $[24.4\%, 30.4\%]$ of the calls from AI authors, compared with 16.0\% of the calls from human authors and 27.0\% of the calls from Mathlib contributors. (To enable a fair comparison, the value for AI authors is computed for a subsample that calls as many distinct theorems as human authors, see Methods.) Although AI authors and human authors call theorems of similar compression debt once lengths are fixed (Fig.~\ref{fig:take}(B)), AI authors return more often to a small set of theorems.

\suppsection{Displacement between AI and human main theorems}{supp:s5}
\suppsub{Robustness of the displacement results}{supp:robust}

Supplementary Table~\ref{tab:robust} gives the displacement in compression debt $\Delta\delta$ (Eq.~\ref{eq:displacement}) for each human sample and for six alternatives: (1) a different way of unfolding, (2) only the human projects built on Lean v4.27 or later, (3) the written length taken over the whole project, (4) the AI main theorems of one paper resampled together, (5) the main theorems whose statements have five tokens or fewer removed, and (6) thirds of unfolded statement length in place of written statement length. The confidence interval for all of these alternatives lies above zero, replicating the original effect direction. The displacement is smallest when the written length is taken over the whole project ($+2.31$ for the primary sample), and largest for the recent versions of Lean ($+6.62$ for the primary sample), where only five projects of the primary sample remain and the confidence interval is wide.

\begin{table}[!htbp]
\centering
\caption{Displacement in compression debt $\Delta\delta$ (AI authors minus human authors) across samples and definitions.}
\label{tab:robust}
\begin{threeparttable}
\CompactTableSetup
\begin{tabular}{@{}l l l l@{}}
\toprule
\textbf{Definition} & \textbf{Primary (51 projects)} & & \textbf{Full (110)} \\
\midrule
Baseline & $+4.15$ $[2.75, 5.83]$ & & $+4.43$ $[3.55, 5.93]$ \\
Alternative unfolding & $+4.04$ $[2.69, 5.36]$ & & $+4.14$ $[3.10, 5.31]$ \\
Recent versions of Lean only & $+6.62$ $[2.19, 7.35]$ & & $+4.73$ $[3.84, 7.06]$ \\
Written length over the whole project & $+2.31$ $[1.17, 3.70]$ & & $+2.23$ $[1.33, 3.36]$ \\
AI main theorems of one paper resampled together & $+4.15$ $[2.60, 5.71]$ & & $+4.43$ $[3.54, 5.95]$ \\
Statements of five tokens or fewer removed & $+3.02$ $[2.18, 4.85]$ & & $+3.89$ $[3.03, 5.08]$ \\
Bins by unfolded statement length & $+4.77$ $[3.38, 6.21]$ & & $+5.10$ $[3.97, 6.79]$ \\
\bottomrule
\end{tabular}
\begin{tablenotes}[flushleft]
\footnotesize
\item Columns give the primary and full human samples, and rows give the baseline and six alternatives. Human projects are measured at the Lean versions specified in the projects, and the row for recent versions keeps only the projects built on Lean v4.27 or later (5 and 58 projects). Entries are differences with 95\% confidence intervals, all of which lie above zero.
\end{tablenotes}
\end{threeparttable}
\end{table}

\suppsub{Written proof length and supporting lemmas}{supp:support}

The written proof length of a main theorem counts the lemmas written for its proof (Eq.~\ref{eq:written}), but the written statement length counts the statement as written, without the definitions written for it. This choice matters for OpenAI's release, where 97\% of the main theorems state their theorem with at least one definition (a median of 11 definitions). Counting these definitions raises the median written statement length of the AI main theorems from 31 to 471 tokens, and lowers their median deductive compression from 8.60 to 5.62. Two of the comparisons in the main text do not depend on this choice. Removing the main theorems whose statements have five tokens or fewer gives a displacement in deductive compression of $\Delta D=+2.29$ $[1.69, 3.27]$, and comparing main theorems with the same unfolded statement length (which counts every definition) gives the ratios of Supplementary Table~\ref{tab:ratio}. Matching each AI main theorem to the human main theorems whose unfolded proof length differs by less than a factor of $e^{0.5}$, i.e., to human main theorems that rely on a similar amount of mathematical content, gives a ratio of 4.1 $[2.1, 10.3]$.

\begin{table}[!htbp]
\centering
\caption{Ratio of the written proof length of AI authors to that of human authors.}
\label{tab:ratio}
\begin{threeparttable}
\CompactTableSetup
\begin{tabular}{@{}l l@{}}
\toprule
\textbf{Lengths held fixed} & \textbf{Ratio} \\
\midrule
Written statement length & 23.5 $[13.4, 45.0]$ \\
Unfolded statement length & 16.0 $[6.6, 40.1]$ \\
Written and unfolded statement length & 17.8 $[6.7, 49.1]$ \\
Unfolded statement length and unfolded proof length & 6.7 $[3.5, 12.1]$ \\
All three lengths & 6.8 $[3.5, 12.9]$ \\
\bottomrule
\end{tabular}
\begin{tablenotes}[flushleft]
\footnotesize
\item Every regression has fixed effects for field group and gives the two samples the same total weight (Methods). Brackets give 95\% confidence intervals from 2,000 bootstrap replicates of human projects and AI main theorems.
\end{tablenotes}
\end{threeparttable}
\end{table}

The supporting lemmas for an AI main theorem are often written for that main theorem alone, as of the 366,552 declarations that support at least one AI main theorem, 93\% support exactly one of these theorems, and 96\% support the main theorems of only one paper. 

\clearpage
\suppsection{Revision of proofs}{supp:s6}
\suppsub{Tracking of Mathlib theorems over time}{supp:tracking}

Because files are renamed and split over time, we search for each theorem first in the file that introduces the theorem and then in the file that holds the theorem at the version that we measure, which locates 94\% to 98\% of the 23,020 theorems of the call analysis (Methods) at every time period. For the 7,836 of the 21,009 tracked theorems whose lines have not changed since entry, 7,749 have the same counts at entry and at the version that we measure.

\suppsub{Review capacity}{supp:review}

\begin{figure*}[!ht]
\centering
\includegraphics[width=\textwidth]{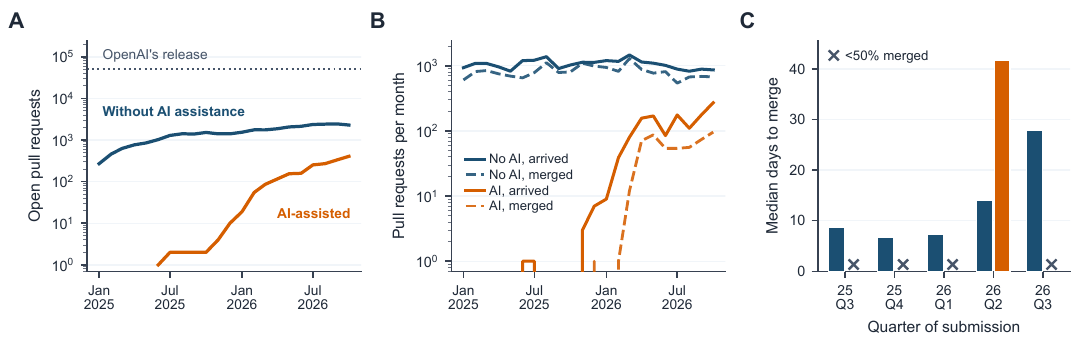}
\caption{\textbf{Arrival and merging of pull requests in Mathlib.} (A) Number of open pull requests at the end of each month, for pull requests without AI assistance and for AI-assisted pull requests. The dotted line marks the number of pull requests that corresponds to OpenAI's release. (B) Number of pull requests that arrive (solid lines) and that are merged (dashed lines) in each month. (C) Median number of days to merge, by quarter of submission. Crosses mark the quarters in which fewer than half of the AI-assisted pull requests have been merged, so that the median is not reached.}
\label{fig:prs}
\end{figure*}

In our analyses we found that pull requests arrive in Mathlib substantially faster than these pull requests are merged. In October 2026, 865 pull requests without AI assistance arrived and 676 were merged (Supplementary Fig.~\ref{fig:prs}(B)), with 2,703 pull requests open at the end of the month when AI-assisted pull requests were counted as well (Supplementary Fig.~\ref{fig:prs}(A)). Meanwhile, OpenAI's release contains 448,841 declarations, corresponding to roughly 52,000 pull requests (at the mean of 8.6 declarations per human pull request), which is roughly 19 times the number of open pull requests.

Additionally, AI-assisted pull requests take longer to merge than pull requests without AI assistance (Supplementary Fig.~\ref{fig:prs}(C)). In four of the five quarters of submission, fewer than half of the AI-assisted pull requests have been merged, so their median number of days to merge is not reached, while the median in the second quarter of 2026 is longer for AI-assisted pull requests.

\end{document}